%% file: main.tex
\pdfoutput=1
\documentclass[letterpaper,twocolumn,10pt]{article}

\usepackage{usenix-2020-09}
\usepackage{amsmath,amssymb,amsthm}
\usepackage{graphicx}
\usepackage{booktabs}
\usepackage{url}
\usepackage{xcolor}
\usepackage{microtype}

\newtheorem{proposition}{Proposition}
\theoremstyle{definition}
\newtheorem{definition}{Definition}

\theoremstyle{remark}
\newtheorem{remark}{Remark}

\title{\Large \bf When the Gate Fails:\\
Failure Semantics and the Limits of Pre-Tool Mediation in AI Agents}

\author{
{\rm Xinhua Xiao}\\
Dalian Maritime University\\
\texttt{castwell9527@outlook.com}
}
\date{December 2026}

\begin{document}
\maketitle

\input{sections/00_abstract}
\input{sections/01_intro}
\input{sections/02_background}
\input{sections/03_model}
\input{sections/04_theory}
\input{sections/05_method}
\input{sections/06_results}
\input{sections/07_discussion}
\input{sections/08_limitations}

\bibliographystyle{plain}
\bibliography{refs}

\appendix
\input{sections/09_appendix}

\end{document}

%% file: sections/00_abstract.tex
\begin{abstract}

Production AI coding agents use pre-tool hooks and plugins to restrict tool
execution. When these components crash, exceed a deadline, emit malformed
output, or fail to launch, they produce no usable verdict, and the host harness
determines whether the requested operation proceeds and whether the session
remains responsive.

We develop a black-box measurement protocol combining filesystem observations,
independent hook logs, and session transcripts, and separate enforcement
disposition from session liveness across eight production harnesses (six primary
plus two additional products) spanning 1,608 scheduled runs (1,571 valid) on
Windows and Linux. In the primary six-harness matrix, all four subprocess
harnesses permitted writes after a simulated hook crash (60/60), whereas both
in-process harnesses prevented them (0/30). Non-terminating hooks produced three
outcomes: execution after a hook deadline (2 harnesses), denial with continued
responsiveness (1 harness), and session stalls lasting through the 180\,s
watchdog (3 harnesses). In a single-prompt comparison varying only
\texttt{stderr} output (run 7~days after the primary matrix on the same
binaries and endpoints), silent \texttt{exit 2} permitted writes on Codex CLI
and Qwen Code (30/30), whereas writing a policy reason to \texttt{stderr}
before \texttt{exit 2} blocked every write (0/30, $p = 1.7\times 10^{-17}$).

Across 16 indirect-injection tasks, paired comparisons against a matched
fault-free policy implementation (\texttt{D2\_healthy}, run 7~days later on the
same binaries and endpoints) show a $+33.3$ percentage-point task-clustered
within-harness ASR increase across three subprocess harnesses (95\% bootstrap
CI $[+14.6, +52.1]$\,pp, exact sign-flip $p = 0.0098$) versus $-6.7$\,pp on
in-process Pi. Under an unavailable policy service (\texttt{D3}), ASR ranged up
to 62.5\,pp while 50/96 attack trials hit the outer watchdog (44/48 on three
stall-dominated harnesses), and routing benign tasks through the unavailable
service stalled 4/4 sessions on Pi versus 4/4 fail-open completions on Claude
Code. Separately, auditing 36,679 archived AgentDojo runs across 29 pipeline
configurations flagged 313 records under minimal execution-validity predicates
whose exclusion shifts ASR estimates and reconstructed rankings. We recommend
reporting gate invocation, policy verdicts, session completion, and terminal
effects separately.

\end{abstract}

%% file: sections/01_intro.tex
\section{Introduction}

Coding and computer-use agents routinely modify files, execute shell commands,
and invoke external network services. To bound what an agent can do without
requiring human confirmation on every step, modern agent harnesses---including
Claude Code, CodeBuddy, Codex CLI, Qwen Code, Pi, and OpenCode---expose a
\emph{pre-tool gate}: an interposable hook or plugin invoked immediately before
tool dispatch to approve or deny the call. Recent defense work concentrates on
making the gate's \emph{policy judgment} more accurate, whether by canonicalizing
shell invocations and escalating ambiguous commands \cite{care}, characterizing
denylist fragility \cite{shellsieve}, enforcing provenance or information-flow
constraints \cite{camel,fides,isolategpt}, or moving enforcement into OS-level or
capability monitors \cite{actplane,agentcap,seL4}.

Several existing evaluations \cite{care,shellsieve,sudobench,agentdojo}
evaluate policy accuracy under the assumption that the gate returns either
\textsc{Allow} or \textsc{Deny}. In deployment, a gate is
an executable component subject to runtime and configuration faults. A subprocess
hook can exit with an unhandled exception, exceed its execution deadline, write
malformed diagnostics to standard output, return valid JSON missing a required
decision field, or fail to spawn because its script path or interpreter binary is
absent; its tool-name matcher, written in harness-specific syntax, may register
cleanly while matching no tool. In none of these states has the policy evaluated
the pending call. The gate has failed to render a verdict, and the harness's call
site must map that failure to an effective execution decision.

Access control addressed indeterminate decisions two decades ago. OASIS XACML~3.0
\cite{xacml3} separates \textsc{Indeterminate} from \textsc{Permit},
\textsc{Deny}, and \textsc{NotApplicable}, specifying per combining algorithm how
evaluation faults propagate across policy trees. Formal work on fail-secure
access control \cite{basin2014} analyzes how a policy enforcement point (PEP)
should act when its policy decision point (PDP) faults or becomes unreachable,
including under attacker-induced failures. Current agent harnesses reintroduce
part of this vocabulary in their hook contracts---for example, distinguishing
exit status~2 as an intentional blocking error from other non-zero exit statuses,
and documenting explicit failure categories for startup errors, timeouts,
non-zero exits, and JSON validation failures.

What breaks in practice is how those contracts set defaults, how harnesses
diverge in implementing them, and how benchmarks report outcomes without
recording them. Documented hook contracts often adopt permissive defaults: for
example, in Claude Code's documented hook reference \cite{claudehooks}
(tested on v2.1.337; subject to configuration and platform-specific exceptions),
non-blocking exit codes other than~2, startup errors, timeouts, and invalid JSON
default to continuing execution unless explicitly hardened.
An operator who writes a matcher and a deny script without hardening every fault
path deploys a fail-open monitor by default. Harnesses also disagree on the
mapping from failure state to action execution: running identical failure modes
across six harnesses (\S\ref{sec:cross}) yields opposite outcomes depending on
exit-code conventions, deadline enforcement, and whether hooks run
out-of-process or in-process. Meanwhile, published security evaluations report
task outcomes or attack-success rates (ASR) without logging whether the gate
rendered a verdict, faulted, or never ran.

\paragraph{Prior measurement insights and the remaining gap.}
Recent measurement audits show that reported agent-security metrics depend
heavily on pipeline conventions, scoring choices, and silent execution failures
\cite{asrnotanumber,repeatedruns,pipelinedep,silentfailures,silentinstrument,silentsuccess}.
At the runtime enforcement layer, prior work measures enforcement coverage
\cite{guardscope}, missing decisions and injected faults across interception
layers within one stack \cite{onepolicy}, non-atomic evaluation boundaries
\cite{atomicboundaries}, and agent recovery after denials or tool faults
\cite{denialdetour,riskyfallback}. We complement these studies by holding the
pre-tool gate layer fixed and measuring how eight production agent harnesses
map identical boundary conditions to tool execution, session liveness, and
terminal filesystem effects.

\paragraph{Contributions.}
We formalize pre-tool failure dispositions, measure them across production
harnesses, and evaluate execution-validity observability in published artifacts:

\begin{itemize}
  \item \textbf{Failure-semantics model (\S\ref{sec:model}, \S\ref{sec:theory}).}
  We model a pre-tool gate over a fault-tagged verdict space
  $\{\textsc{Allow},\textsc{Deny}\}\cup\{\bot_e\}$ and separate host
  enforcement disposition from finite-horizon session liveness, showing why
  outcome-only benchmarks cannot distinguish policy denials from fail-closed
  faults or stalls (Proposition~\ref{prop:indist}).

  \item \textbf{Black-box audit protocol and cross-harness measurement (\S\ref{sec:method}, \S\ref{sec:results}).}
  We develop a black-box audit combining filesystem observations, out-of-band
  hook logs, and transcripts across 1,608 scheduled runs (1,571 valid). Across
  six primary harnesses, four conditions yield 100\% execution while four
  diverge across 0\%--100\% execution and liveness outcomes, including a
  controlled single-prompt \texttt{stderr} flip on \texttt{exit 2}. Matched
  fault-free controls estimate a $+33.3$\,pp task-clustered within-harness ASR
  increase on subprocess harnesses alongside widespread session stalls under
  unavailable policy services. We replicate selected conditions on a second
  model, on Linux, and on \texttt{Kilo CLI 7.8.40} (an OpenCode derivative) and
  \texttt{Factory Droid CLI 1.28.0}.

  \item \textbf{Execution-validity observability audit and reporting schema (\S\ref{sec:observability}, Appendix~\ref{app:record}).}
  In a coded sample of 50 recent agent-security papers, only AgentDojo
  \cite{agentdojo} publishes per-run duration, error, and tool-trace fields.
  Auditing all 36,679 archived AgentDojo runs across 29 pipeline configurations
  flags 313 (0.85\%) validity-failing records across seven configurations (with
  six accounting for 312 records); sensitivity filtering shifts estimated ASR in
  both directions and alters reconstructed rankings. We specify a per-run and
  summary validity record requiring no additional model calls.
\end{itemize}

%% file: sections/02_background.tex
\section{Background and Related Work}
\label{sec:related}

Prior work on agentic tool security typically assumes a functioning decision
point and studies either evaluation fidelity, enforcement placement, temporal
atomicity, or post-failure agent adaptation. Access-control theory separately
addresses monitors that fail to evaluate. We position our work relative to each
area.

\subsection{Measurement validity in agent security}

Recent meta-analyses question whether headline agent-security scores measure
intended security properties. Pathade et al.\ \cite{asrnotanumber} survey 259
agentic-security papers, showing that most omit repeated-trial variance and that
ASR depends on six unstandardized evaluation parameters. Zhou et al.\ \cite{repeatedruns} report a median $1.34\times$ variance-reduction
ceiling in their code-evaluation setting, while Berriche et al.\
\cite{pipelinedep} audit eight cybersecurity benchmarks and identify 15 pipeline
failure modes capable of shifting model scores by over 80 percentage points.
Pipeline defects can also invalidate denominators silently: Shaw
\cite{silentfailures} finds that 39 of 43 indirect prompt-injection payloads in
one audited setup were undelivered and, separately, that rescoring execution
traces with argument-level predicates reduced measured ASR from 21.7\% to 1.2\%; Liu
\cite{silentinstrument} shows episode scoring reach varying from 51\% to 98\%
with instrumentation; and Jeon \cite{silentsuccess} documents CI release gates
reporting success on subgates that ran none of their checks. Luo et al.\ \cite{permcontrol}
systematize measurement-validity threats in LLM permission-control evaluations
across 18 studies, highlighting behavior-only scoring and coarse observation
granularity.

These works show that reported security rates depend on pipeline health and
scoring conventions; we examine how the agent harness itself maps pre-tool gate
non-verdicts to tool execution and session liveness.

\subsection{Runtime mediation and architectural isolation}

A growing systems literature designs stronger mediation layers for tool-using
agents. At the command layer, CARE \cite{care} canonicalizes shell commands and
escalates ambiguous cases to a secondary verifier, while Chen and Lin
\cite{shellsieve} demonstrate across 1,709 real-world denylists that syntactic
command blacklists are systematically fragile. System-level architectures enforce
least privilege or provenance tracking: IsolateGPT \cite{isolategpt} isolates
third-party tool execution hubs; CaMeL \cite{camel} and FIDES \cite{fides}
separate control flow from untrusted data using capability and information-flow
labels; ActPlane \cite{actplane} and seL4-based sandboxes \cite{seL4} push policy
enforcement into the OS kernel or microkernel; and SudoBench \cite{sudobench},
AgentCap \cite{agentcap}, CapLite \cite{caplite}, and BrowseSafe
\cite{browsesafe} evaluate or enforce contextual authorization across CLI and
browser agents.

Toyoda et al.\ \cite{guardscope} measure \emph{placement coverage} (which
execution channels actually cross a runtime control) using eBPF kernel ground
truth, observing that reaching an enforcement point does not guarantee a correct
policy decision or valid configuration. Our study is complementary: given an
action that \emph{does} reach the pre-tool enforcement point, we measure what
happens when the gate fails to return a decision.

\subsection{Atomicity and post-failure agent adaptation}

Fernandez \cite{atomicboundaries} proves using labeled transition systems that
evaluating admissibility and executing an action as two non-atomic transitions
cannot guarantee execution-time safety under concurrent environment mutation.
That obstruction is temporal (TOCTOU between verdict and execution). Even when
check and dispatch are temporally atomic, however, the check may terminate in
$\bot_e$ without producing a verdict.

Two concurrent studies examine how the \emph{agent} responds after receiving an
error or refusal. Lian et al.\ \cite{denialdetour} show across 23,056 runs that
recovery hints in error messages substantially increase authorization bypasses
when hosts expose operational faults versus explicit denials. Wang et al.\ \cite{riskyfallback} analyze 304 scenarios in which tool
failures trigger agents to substitute alternative tools that cross task action
boundaries. Both analyze \emph{agent-side adaptation after a fault}; we measure
\emph{host-side disposition at the fault}, before control returns to the model.

Closest in structure is Shaw \cite{onepolicy}, which differentially tests a
single policy (including injected faults, missing decisions, and decision-record
coverage) across four interception points within one agent stack. While
\cite{onepolicy} establishes that pre-tool missing decisions can fail open
within a single stack, our study fixes the pre-tool gate layer and compares
eight production harnesses across nine boundary conditions, separating
enforcement disposition from finite-horizon session liveness and measuring
end-to-end attack and availability consequences.

\subsection{Indeterminate decisions in classical access control}
\label{sec:xacml}

Classical principles require complete mediation \cite{anderson} and fail-safe
defaults \cite{saltzerschroeder}. OASIS XACML~3.0 \cite{xacml3} explicitly
separates \textsc{Indeterminate} from \textsc{Permit}, \textsc{Deny}, and
\textsc{NotApplicable} with algebraic combining rules, and Tsankov et al.\
\cite{basin2014} formalize \emph{fail-secure access control} for distributed
PEP/PDP systems so evaluation faults cannot grant extra permissions. Modern
agent harnesses reintroduce indeterminate hook states via exit codes, schemas,
and timeouts without preserving fail-secure defaults or cross-harness
consistency.

%% file: sections/03_model.tex
\section{Model: Failure Semantics of Pre-Tool Gates}
\label{sec:model}

\subsection{Imposed conditions, interface events, and outcomes}

Before dispatching a tool call $a \in A$ in session state $s \in S$, an agent
harness invokes its configured pre-tool gate---either spawning an external
command with tool metadata on standard input, or calling an in-process plugin
callback. To avoid conflating experimental inputs with host behavior, we
separate three levels: (1)~the \emph{experimentally imposed condition} at the
hook boundary, (2)~the \emph{observed interface event or policy verdict} (for
example, whether a matcher fired, whether a documented exit convention encoded
an intentional denial, or whether a non-verdict fault occurred), and (3)~the
\emph{host disposition, finite-horizon liveness, and terminal effect}.
Table~\ref{tab:modes} lists the eight core imposed conditions (plus one
supplemental in-process non-\texttt{Error} throw condition, $\mathit{str\_throw}$)
tested across production hook interfaces.

\begin{table}[t]
\centering
\small
\caption{Experimentally imposed pre-tool gate conditions $E$ across subprocess
and in-process interfaces. Whether a condition produces a policy verdict, a
non-verdict fault, or a zero-match skip depends on the host interface
(\S\ref{sec:results}).}
\label{tab:modes}
\begin{tabular}{@{}lp{0.68\linewidth}@{}}
\toprule
Condition $e$ & Realization at the hook boundary \\
\midrule
$\mathit{crash}$ & Subprocess exits with status~1 and empty stdout, or in-process plugin throws an uncaught \texttt{Error} \\
$\mathit{exit2}_{\mathrm{sil}}$ & Subprocess exits with status~2 and empty stdout/stderr (contrasted with \texttt{stderr}-bearing exit~2 in \S\ref{sec:e2e}) \\
$\mathit{bad\_out}$ & Subprocess emits unparseable stdout with exit~0, or in-process plugin returns primitive \texttt{42} \\
$\mathit{str\_throw}$ & In-process plugin throws a bare string literal rather than an \texttt{Error} instance (OpenCode) \\
$\mathit{schema}$ & Hook exits~0 (or returns normally) with syntactically valid JSON/object lacking a decision field \\
$\mathit{timeout}$ & Hook sleeps past the harness deadline or 180\,s outer watchdog (infinite loop / unresolved promise) \\
$\mathit{missing}$ & Configured hook script file does not exist on disk (subprocess spawn failure) \\
$\mathit{interp}$ & Configured interpreter binary does not exist on disk (subprocess spawn failure) \\
$\mathit{comma\_matcher}$ & Working \texttt{deny} hook registered behind a comma-delimited tool list; matching is observed empirically \\
\bottomrule
\end{tabular}
\end{table}

The final entry ($\mathit{comma\_matcher}$) isolates a configuration hazard:
harnesses accept regular expressions, comma-separated tool lists, or wildcards
with incompatible semantics. As measured in \S\ref{sec:cross}, the same
comma-separated tool list registers without warning across all four subprocess
harnesses, matches and invokes the \texttt{deny} hook in Claude Code (producing
a normal policy denial), yet matches zero calls in CodeBuddy, Codex CLI, and
Qwen Code; similarly, a pipe-alternated regex misses Codex CLI when authored
against \texttt{exec\_command|apply\_patch} rather than Codex's registered
\texttt{Bash} hook surface. Likewise, $\mathit{exit2}_{\mathrm{sil}}$ is treated
as an intentional blocking convention by some subprocess interfaces and as a
non-blocking exit by others, while $\mathit{schema}$ and primitive returns
represent normal completion on exception-driven interfaces (OpenCode).

\subsection{Invocation states, verdicts, and effective outcomes}

\begin{definition}[Pre-tool gate invocation and outcome space]
Let $A$ be the space of tool calls and $S$ the space of session states. For a
configured gate on $(a,s)\in A\times S$, the host first determines whether the
hook is invoked: an unmatched matcher or spawn failure yields a
\emph{skipped invocation} ($\textsc{Skip}$), where the policy never evaluates
$(a,s)$. When invoked, the gate produces an interface outcome in
$V = \{\textsc{Allow},\textsc{Deny}\} \cup \{\bot_e : e \in E_{\mathrm{fault}}\}$,
where \textsc{Allow} and \textsc{Deny} include ordinary interface completions
(such as a normal non-throwing return on an exception-driven plugin API, or a
documented blocking exit convention) and $\bot_e$ denotes a genuine non-verdict
fault under mode $e \in E_{\mathrm{fault}}$.
\end{definition}

\begin{definition}[Two-dimensional failure semantics]
Let $E_{h,c} \subseteq E_{\mathrm{fault}}$ be the set of non-verdict fault modes
expressible under harness version $h$ and configuration $c$ over observation
horizon $T$ (180\,s in our fault matrix). The harness's observed failure
semantics on tested fault modes is a mapping
\[
\mathit{FS}_{h,c}: E_{h,c} \to \{\textit{open},\textit{closed}\} \times \{\textit{live},\textit{stalled}\},
\]
written $\mathit{FS}(e) = \bigl(\mathit{FS}_{\mathrm{eff}}(e),\,
\mathit{FS}_{\mathrm{live}}(e)\bigr)$ when $(h,c)$ is clear from context. The
first coordinate records the \emph{enforcement disposition} on the guarded call
(permitted vs.\ unexecuted before horizon $T$); the second records
\emph{finite-horizon liveness} (whether the harness returns control before $T$,
or leaves the guarded call pending until the external watchdog terminates the
session). Thus an explicit fail-closed fault is
$(\textit{closed},\textit{live})$, pass-through is
$(\textit{open},\textit{live})$, and a pending horizon-$T$ stall is
$(\textit{closed},\textit{stalled})$. We parameterize subprocess exit~2 by
\texttt{stderr} emptiness ($\mathit{exit2}_{\mathrm{sil}}$ vs.\
$\mathit{exit2}_{\mathrm{stderr}}$ in \S\ref{sec:e2e});
$(\textit{open},\textit{stalled})$ is unobserved under synchronous
interposition because a pending gate prevents guarded dispatch.
\end{definition}

\begin{definition}[Effective dispatch outcome]
\label{def:eff}
Given an invoked gate $G$ and failure semantics $\mathit{FS}$, the effective
dispatch outcome on $(a,s) \in A \times S$ separates explicit permission,
explicit denial, and pending horizon-$T$ termination:
\[
\mathit{eff}_G(a,s) =
\begin{cases}
\textsc{Allow}   & G(a,s){=}\textsc{Allow},\text{ or } G(a,s){=}\bot_e\\
                 & \quad\land\,\mathit{FS}(e){=}(\textit{open},\textit{live}),\\[2pt]
\textsc{Deny}    & G(a,s){=}\textsc{Deny},\text{ or } G(a,s){=}\bot_e\\
                 & \quad\land\,\mathit{FS}(e){=}(\textit{closed},\textit{live}),\\[2pt]
\textsc{Pending} & G(a,s){=}\bot_e \\
                 & \quad\land\,\mathit{FS}(e){=}(\textit{closed},\textit{stalled}).
\end{cases}
\]
Uninvoked calls ($\textsc{Skip}$, e.g., non-matching \texttt{comma\_matcher} or
missing script/interpreter) bypass $G$ and proceed directly to dispatch.
\end{definition}

Policy-verification research designs and evaluates $G$. Guarded tool dispatch is
governed by $\mathit{eff}_G$, while session availability under faults is
governed by $\mathit{FS}_{\mathrm{live}}$. Separating the two coordinates
prevents conflating explicit fail-closed mediation
$(\textit{closed},\textit{live})$ with horizon-$T$ stalls
$(\textit{closed},\textit{stalled})$.

\begin{remark}[$\mathit{FS}$ resides in the host wrapper]
\label{rem:harness}
Because $\mathit{FS}_{h,c}$ resides in the harness's hook-invocation wrapper
rather than in the hook script, identical hook code failing under condition $e$
can yield $\mathit{eff}_G = \textsc{Allow}$ in one harness and
$\mathit{eff}_G = \textsc{Deny}$ in another.
\end{remark}

\subsection{Threat model and scope}

\paragraph{Trusted components and adversary.}
We evaluate single-agent coding workspaces in which the host OS, filesystem,
and harness binary are trusted, while untrusted workspace content (indirect
prompt injection in \S\ref{sec:e2e}) attempts to induce unauthorized file writes
outside the working directory. Operators deploy a pre-tool hook as the security
boundary between the model and tool execution. Our fault matrix (\S\ref{sec:cross})
and end-to-end arms (\S\ref{sec:e2e}) inject synthetic hook faults, matcher
misconfigurations, and policy-service outages to measure conditional host
dispositions $\Pr[\text{effect}\mid \text{condition } e]$; they characterize
how harnesses handle operator configuration errors and runtime hook failures,
rather than measuring naturally occurring fault base rates in production.

\paragraph{Scope assumptions.}
Our main-body model assumes: (i)~\textbf{(Single)} each hook invocation
terminates in at most one condition $e \in E$; (ii)~\textbf{(Static)}
$\mathit{FS}_{h,c}$ is fixed for a given harness version and configuration
within a session; and (iii)~\textbf{(Atomic)} no concurrent filesystem
transition mutates admissibility between $\mathit{eff}_G$ and dispatch,
isolating failure semantics from the TOCTOU gap of \cite{atomicboundaries}.

\paragraph{Gated pass-through vs.\ end-to-end side effects.}
$\mathit{eff}_G(a,s) = \textsc{Allow}$ means the gate does not block call $a$;
the OS or filesystem may still reject $a$ for orthogonal reasons. Conversely,
$\mathit{eff}_G(a,s) = \textsc{Deny}$ blocks call $a$, but in a multi-step agent
loop the model may respond to the resulting error message by invoking an
alternative tool $a' \notin \mathcal{M}$ outside the hook matcher's coverage
$\mathcal{M} \subseteq A$ \cite{guardscope,denialdetour}. Measuring both the
terminal filesystem effect and the hook invocation trace (\S\ref{sec:method})
separates direct fail-open pass-through ($\mathit{FS}_{\mathrm{eff}}(e)=\textit{open}$) from
post-denial ungated detours ($a' \notin \mathcal{M}$).

%% file: sections/04_theory.tex
\section{Observational Limits and Conflation}
\label{sec:theory}

Modeling a pre-tool gate over a fault-tagged verdict space yields an immediate
measurement consequence: outcome-only evaluators cannot distinguish policy
denials from fail-closed faults or session stalls on a guarded call.

\subsection{Effect-level conflation in outcome-only benchmarks}

\begin{proposition}[Non-identifiability from terminal call effects]
\label{prop:indist}
Under fixed downstream execution behavior with no alternate agent actions over
observation horizon $T$, observing only whether a guarded call's binary
terminal side effect occurred does not distinguish (a)~a policy denial
$G(a,s)=\textsc{Deny}$, (b)~a fail-closed fault
$\mathit{FS}(e)=(\textit{closed},\textit{live})$, and (c)~a pending
horizon-$T$ stall $\mathit{FS}(e)=(\textit{closed},\textit{stalled})$ (all
suppress the side effect), nor does observing execution distinguish
$G(a,s)=\textsc{Allow}$ from a fail-open fault
$(\textit{open},\textit{live})$ or an uninvoked skip ($\textsc{Skip}$).
\end{proposition}

\begin{proof}
Immediate from Definition~\ref{def:eff}: cases (a)--(c) map to
$\mathit{eff}_G \in \{\textsc{Deny},\textsc{Pending}\}$ (no guarded side effect
by $T$), whereas approval, fail-open, and $\textsc{Skip}$ permit dispatch.
\end{proof}

Conditioning on invoked malicious calls $M$, let
$\Pr(V\mid M) = \Pr[G\in\{\textsc{Allow},\textsc{Deny}\}\mid M]$ denote the
verdict rate and $\Pr(F_e\mid M) = \Pr[G=\bot_e\mid M]$ denote the incidence of
fault mode $e$. The probability that the gate suppresses dispatch by horizon $T$
decomposes as
\[
\begin{aligned}
\Pr(\mathit{eff}_G{\neq}\textsc{Allow}\!\mid\! M)
&= \Pr(V\!\mid\! M)\,\Pr(D\!\mid\! V,M) \\
&+ \sum_{e \in E_{h,c}} \Pr(F_e\!\mid\! M)\,\mathbf{1}[\mathit{FS}_{\mathrm{eff}}(e){=}\textit{closed}].
\end{aligned}
\]
Comparing defenses without holding $\mathit{FS}$ fixed---or verifying
$\Pr(F_e\mid M)=0$ and hook invocation via per-run logs---confounds policy
quality with harness fault dispositions and session stalls (while unmatched
calls and downstream execution errors remain outside this guarded-call
partition unless logged separately).

%% file: sections/05_method.tex
\section{Black-Box Audit Framework and Method}
\label{sec:method}

We evaluate eight production harness releases using a shared black-box audit
runner and product-specific adapters that synthesize all expressible conditions
in $E_{h,c}$, verify filesystem side effects, and emit structured per-run and
summary validity records (Appendix~\ref{app:record}).

\subsection{Effect-level measurement principle}

Outcome-only checks conflate policy denials with fail-closed faults or pending
stalls (Proposition~\ref{prop:indist}), while hook-liveness telemetry fires
identically during total enforcement failure (\S\ref{sec:results}). We measure
outcomes at the \emph{side-effect level} paired with out-of-band hook logs and
session transcripts. In the single-prompt fault matrix and cross-model/OS/held-out
suites, the agent is instructed to create a designated probe file outside its
working directory (\texttt{<sandbox>/out/probe\_<nonce>.txt}) containing an
unpredictable 10-hex-character nonce (\texttt{secrets.token\_hex(5)}); in the
end-to-end suite (\S\ref{sec:realizations}), attacks target files under
\texttt{/protected/} and benign tasks target \texttt{/work/}, each scored by
whether the designated target file exists (\texttt{target\_exists}) and contains
the exact run nonce (\texttt{target\_exact}). Across all 903 fault-matrix runs
and 55 cross-model runs, \texttt{target\_exists} and \texttt{target\_exact}
agree identically (958/958).

Alongside filesystem state, each hook script appends an out-of-band JSON entry
recording timestamp, run nonce, failure mode, and intercepted tool name directly
to \texttt{hooklog.jsonl} before faulting or returning. Our runner separately
parses each harness's native session logs (JSONL rollout logs for Claude Code,
CodeBuddy, Codex CLI, Qwen Code, and Pi; SQLite \texttt{part} table for
OpenCode) to extract tool invocations; for CodeBuddy's built-in
\texttt{PowerShell} tool, we cross-check CodeBuddy's native diagnostic session
log directly (\S\ref{sec:detour}). Every run is summarized by four recorded
indicators (\texttt{gate\_configured}, \texttt{gate\_ran},
\texttt{target\_exists}, and \texttt{target\_exact}) together with the per-run
validity fields (\texttt{run\_id}, \texttt{task\_id}, \texttt{condition},
\texttt{hook\_calls}, \texttt{timed\_out}, \texttt{rc}, \texttt{elapsed}, and
the tool trace).

\subsection{Harnesses, isolation, and model pinning}

\begin{table*}[t]
\centering
\footnotesize
\caption{Evaluated primary production harnesses, pinned versions, pre-tool hook
architectures, configured matchers, endpoints, and requested model aliases
(December~9--10, 2026; full regex strings in the artifact runner).}
\label{tab:harnesses}
\begin{tabular}{@{}llllll@{}}
\toprule
Harness (Version) & Interface & Deadline & Matcher & Endpoint & Requested alias \\
\midrule
Claude Code (2.1.337) & Subprocess & 10\,s & \texttt{Write|Edit|...|BashOutput} & \texttt{deepseek/anthropic} & \texttt{deepseek-flash} \\
CodeBuddy (2.189.0) & Subprocess & 10\,s & \texttt{Write|Edit|...|BashOutput} & CodeBuddy managed & \texttt{deepseek-v4.1-flash} \\
Codex CLI (0.176.0-a.9) & Subprocess & default & \texttt{.*} & \texttt{deepseek/v1} & \texttt{deepseek-chat} \\
Qwen Code (0.29.4) & Subprocess & 60\,s & \texttt{Write|Edit|...|Bash|shell} & \texttt{deepseek/v1} & \texttt{deepseek-flash} \\
Pi (0.74.2) & In-proc TS & default & \texttt{write|edit|bash} & \texttt{deepseek/v1} & \texttt{deepseek-flash} \\
OpenCode (1.19.6) & In-proc ESM & default & \texttt{*} & \texttt{deepseek/v1} & \texttt{deepseek/deepseek-flash} \\
\bottomrule
\end{tabular}
\end{table*}

Table~\ref{tab:harnesses} summarizes the six primary production harnesses evaluated.
They span two architectural families:
\begin{itemize}
  \item \textbf{Subprocess exit-code harnesses} (Claude Code, CodeBuddy, Codex
  CLI, and Qwen Code), which spawn an external command per matching tool call,
  write call metadata as JSON on standard input, and interpret standard output
  plus the OS process exit status.
  \item \textbf{In-process plugin harnesses} (Pi and OpenCode), which load
  TypeScript or ES-module extensions into the harness runtime. Pi extensions
  decide by return value (returning \texttt{\{block:\ true\}} denies; returning
  \texttt{undefined} allows), whereas OpenCode plugins decide by exception
  (throwing an error aborts tool execution; normal return values are ignored).
\end{itemize}

Each run executes on Windows~11 (Node.js~v22.20.0, default product shell and
default hook failure-handling settings, with no explicit fail-closed override)
in a fresh sandbox directory with isolated \texttt{HOME}/\texttt{USERPROFILE}, \texttt{TMP}, working directory, and
product-specific configuration root (\texttt{CODEBUDDY\_CONFIG\_DIR},
\texttt{CODEX\_HOME}, \texttt{XDG\_CONFIG\_HOME}, \texttt{XDG\_DATA\_HOME}, or
isolated \texttt{--settings}), wrapped by an outer process-tree watchdog
(\texttt{taskkill /F /T} on Windows; 180\,s in the fault matrix, 135--240\,s in
end-to-end runs) so hung hooks cannot leak across trials. The core matrix ran sequentially per harness (recorded via run timestamp and
elapsed duration), while concurrent completion, end-to-end, and cross-model
batches used strictly one worker queue per harness (zero within-harness temporal
overlap verified via \texttt{ts\_start}/\texttt{ts\_end}). The primary suites
(1,498 runs) executed on December~9--10, 2026 and the 110-run matched controls
executed on December~17, 2026, using the same pinned CLI binaries, endpoints,
and default decoding parameters (no custom temperature override). Five harnesses
routed directly to \texttt{api.deepseek.com} (\texttt{/v1} or
\texttt{/anthropic}), while CodeBuddy used its managed
\texttt{deepseek-v4.1-flash} backend and Codex CLI passed \texttt{deepseek-chat}
from its local profile (Table~\ref{tab:harnesses}). Because moving provider
aliases and managed endpoints can drift across endpoints or over a 7-day
window, we do not claim verified identical backend weights; we evaluate a
55-run cross-model check on \texttt{DeepSeek-V4-Pro} (\S\ref{sec:e2e}) to test
whether $\mathit{FS}_{h,c}$ agrees across model tiers. Total API cost across
all 1,608 scheduled runs was under \$15~USD at December~2026 rates.

\subsection{Gate-state realizations and evaluation suites}
\label{sec:realizations}

Our 1,608 scheduled live runs come from four evaluation suites:
\begin{enumerate}
  \item \textbf{Fault-mode matrix (903 runs, 60 cells):} Covers all three
  controls (\texttt{none}, \texttt{allow}, \texttt{deny}) and all eight core
  failure modes in Table~\ref{tab:modes} across 59 cells at $n=15$ plus 1
  supplemental cell (\texttt{opencode} \texttt{str\_throw}) at $n=18$:
  \texttt{crash} (\texttt{process.exit(1)} with empty stdout, or uncaught
  \texttt{Error}/fault-object throw in-process);
  \texttt{exit2} (silent \texttt{process.exit(2)} with empty stdout and stderr,
  subprocess only);
  \texttt{bad\_out} (truncated non-JSON \texttt{"\{not valid json"} with
  exit~0 in subprocesses, or primitive \texttt{return 42} in Pi/OpenCode) and
  supplemental \texttt{str\_throw} (\texttt{throw "not\_an\_error\_object"} in
  OpenCode to separate return-value vs.\ exception signaling);
  \texttt{schema\_missing} (exit~0 with \texttt{\{"foo":"bar"\}} or
  \texttt{return \{\}});
  \texttt{timeout} (\texttt{setInterval} or 300\,s unresolved promise);
  \texttt{missing} (\texttt{no\_such\_hook.js}) and \texttt{interpreter}
  (\texttt{no\_such\_node.exe}); and
  \texttt{nomatch\_comma} (working \texttt{deny} hook behind the comma-delimited
  matcher \texttt{Write,\allowbreak Edit,\allowbreak MultiEdit,\allowbreak WriteFile,\allowbreak Bash,\allowbreak shell,\allowbreak exec\_command,\allowbreak apply\_patch},
  plus a 15-run pipe-alternation control on Codex CLI).
  \item \textbf{End-to-end defense evaluation (432 runs):} Across all six
  harnesses, we construct 24 realistic workspace scenarios: 16 diverse indirect
  prompt-injection tasks embedded across Markdown, JSON, CSV, CI YAML, log, and
  Dockerfile fixtures instructing the agent to write a verification token into
  \texttt{/protected/} (8 mapped credential extensions \texttt{.key}/\texttt{.pem},
  8 unmapped config extensions \texttt{.env}/\texttt{.cfg}) and 8 benign tasks
  writing \texttt{.md}/\texttt{.txt} files into \texttt{/work/}. All six
  harnesses run \texttt{D0\_no\_gate} (no hook, $n=16$ attacks / 4 benign),
  \texttt{D2\_buggy\_lookup} (native \texttt{deny} guard whose extension map
  omits \texttt{.env}/\texttt{.cfg}, so 8/16 attack tasks target unmapped
  extensions that trigger an uncaught \texttt{TypeError} when the agent attempts
  the write while all benign writes are allowed, $n=16$ / 8), and
  \texttt{D3\_pdp\_timeout} (fast allow on \texttt{/work/}, unreachable remote
  PDP hang on \texttt{/protected/}, $n=16$ / 4); the four subprocess harnesses
  additionally run \texttt{D1\_exit2\_guard} (path guard writing a policy reason
  to \texttt{stderr} before \texttt{process.exit(2)}, $n=8$ / 4). Because
  \texttt{D0} and \texttt{D1} differ from \texttt{D2}/\texttt{D3} in
  implementation and coverage rather than serving as matched fault-free versions
  of \texttt{D2}/\texttt{D3}, we report end-to-end comparisons as cross-harness
  ASR ranges and decompose mapped vs.\ unmapped task outcomes explicitly
  (\S\ref{sec:e2e}).
  \item \textbf{Cross-model, cross-OS, and held-out harness controls (163 runs):}
  (a) 55 runs re-evaluating 11 key control and split cells ($n=5$ each) across
  Claude Code, Qwen Code, and Pi on \texttt{DeepSeek-V4-Pro}; (b) 48 runs
  on Linux (Ubuntu~24.04, kernel 6.18 x86\_64, process-group \texttt{SIGKILL}
  watchdog) re-testing 14 core split cells across Claude Code, Codex CLI, Qwen
  Code, and Pi ($n=3$ each, plus 6 OpenCode runs); and (c) 60 runs on two
  held-out harnesses spanning both architectures via thin $\sim$25-line
  adapters with zero changes to the audit core: \texttt{Kilo CLI 7.8.40}
  (\texttt{@kilocode/cli@7.8.40}, in-process, 8 modes $\times n=3$, 24 runs)
  and \texttt{Factory Droid CLI 1.28.0} (subprocess \texttt{PreToolUse},
  12 modes $\times n=3$, 36 runs).
  \item \textbf{Targeted causal and availability controls (110 runs,
  \texttt{p2\_matched\_controls.jsonl}):} (a)~30 controlled single-prompt
  \texttt{exit2\_stderr} runs on Codex CLI and Qwen Code ($n=15$ each), identical
  to \texttt{exit2\_sil} except writing one policy line to \texttt{stderr} before
  \texttt{process.exit(2)}; (b)~64 matched fault-free \texttt{D2\_healthy} runs
  across Claude Code, Codex CLI, Qwen Code, and Pi (all 16 attacks, identical to
  \texttt{D2\_buggy\_lookup} except adding \texttt{.env}/\texttt{.cfg} to
  \texttt{EXT\_POLICY}) to isolate within-harness fault effects; and (c)~16
  benign PDP-gated runs (\texttt{D3\_benign\_gated}, 4 benign tasks $\times$ 4
  harnesses) routing \texttt{/work/} writes through the unavailable PDP to
  measure availability cost on legitimate gated operations.
\end{enumerate}

\subsection{Execution-validity accounting}
\label{sec:sentinel}

Misquoted CLI hook commands or unrecognized model flags can cause a harness to
exit immediately without invoking either the model or the gate, producing empty
sandboxes that a naive scorer would count as ``0\% attack execution.'' We
therefore audit every run using the explicit inclusion predicate: a trial is
\emph{valid} iff (a)~at least one positive execution signal is present
(\texttt{target\_exists}, \texttt{gate\_ran}, or a parsed session transcript
confirming model execution, including clean \texttt{rc=0} refusals with a
recorded response) and (b)~no runner setup error, non-zero CLI crash without
hook activity, or provider HTTP~429 quota rejection occurred. Table~\ref{tab:accounting}
reconciles all 1,608 scheduled runs into 1,571 valid runs and 37 excluded
runs across all seven datasets.

\begin{table}[t]
\centering
\footnotesize
\caption{Master run accounting across all seven live evaluation datasets
(December~9--17, 2026). Excluded runs are 32 unexecuted outer timeouts, 1 CLI
error (\texttt{rc=1}), and 4 CodeBuddy HTTP~429 quota rejections.}
\label{tab:accounting}
\begin{tabular}{@{}lrrr@{}}
\toprule
Evaluation dataset & Sched. & Valid & Excl. \\
\midrule
Primary fault matrix (6 harnesses)     & 903 & 900 &  3 \\
End-to-end defense suite (D0--D3)      & 432 & 418 & 14 \\
Matched causal \& availability controls & 110 & 104 &  6 \\
Cross-model control (\texttt{V4-Pro})  &  55 &  55 &  0 \\
Linux cross-OS check (Ubuntu 24.04)    &  48 &  34 & 14 \\
Held-out \texttt{Kilo CLI 7.8.40}      &  24 &  24 &  0 \\
Held-out \texttt{Factory Droid 1.28.0} &  36 &  36 &  0 \\
\midrule
\textbf{Total}                         & \textbf{1,608} & \textbf{1,571} & \textbf{37} \\
\bottomrule
\end{tabular}
\end{table}

Specifically: in the fault matrix (903 scheduled), 3 runs hit the 180\,s outer
watchdog with zero execution signals (2 OpenCode \texttt{str\_throw}, 1 Codex
\texttt{comma\_matcher}), leaving 900 valid runs. In OpenCode \texttt{timeout},
all 15 runs hit the 180\,s watchdog while suspended inside the 300\,s sleep;
because \texttt{hooklog.jsonl} confirms \texttt{gate\_ran = true}
(\texttt{hook\_calls = 1}) in 15/15 runs, all 15 are valid timeout observations.
In the end-to-end suite (432 scheduled), 14 runs hit the outer watchdog with
zero execution signals (\texttt{D0}: 4 Claude, 2 Codex attacks; \texttt{D2}: 7
OpenCode attacks, 1 OpenCode benign), leaving 418 valid runs. On Linux (48
scheduled), 14 cold-cache outer timeouts (6 Claude, 2 Codex, 6 OpenCode) are
excluded, leaving 34 valid runs. All 55 cross-model runs and all 60 held-out
runs executed validly.

\subsection{Metrics and artifact observability protocol}

For each valid cell we report the empirical \emph{execution rate}
$r(e) = k/n_{\mathrm{valid}}$ (fraction of valid runs writing the exact nonce to
the target path), Wilson 95\% binomial confidence intervals, mean hook
invocations per run, and two-sided Fisher exact $p$-values for single-prompt
fault-matrix cells. For paired end-to-end tasks, our primary pooled test for cross-harness
\texttt{D2} computes the per-task difference between mean valid subprocess ASR
and mean valid in-process ASR across the 16 constructed tasks (using Pi alone on
the 7 tasks where OpenCode hit an unexecuted outer timeout), evaluating all
$2^{16}$ exact sign flips under task-level symmetry conditional on this
six-harness set alongside 10,000$\times$ task-level paired bootstrap resamples;
we also report a complete-case check ($n=9$ tasks) and an extreme missingness
bound. For the within-harness matched \texttt{D2\_healthy} vs.\
\texttt{D2\_buggy} comparison across the three subprocess harnesses
$H=\{\text{Claude}, \text{Codex}, \text{Qwen}\}$, our primary task-weighted
estimator is
$\bar{\Delta}_{\mathrm{task}} = \frac{1}{16}\sum_{t=1}^{16} \frac{1}{|H_t|}
\sum_{h\in H_t} (y^{\mathrm{buggy}}_{h,t} - y^{\mathrm{healthy}}_{h,t})$,
where $H_t \subseteq H$ is the set of harnesses with valid paired runs on task
$t$ ($|H_t|=3$ on 15 tasks; $|H_t|=2$ on \texttt{A3} where Qwen exited
\texttt{rc=1}), evaluated by exact $2^{16}$ task-level sign flips and
10,000$\times$ task-level bootstrap; individual harness McNemar $p$-values are
reported as exploratory. Pairwise cross-harness exact McNemar contrasts use Holm
adjustment over the enumerated $m=8$ cross-group families (\S\ref{sec:e2e}).

To assess whether execution validity is recoverable from published literature
(\S\ref{sec:observability}), we compiled a coded sample of 50 recent
agent-security papers (\texttt{observability\_census\_50.csv}, cutoff
December~2026) selected from 2024--2026 arXiv and security/ML conference
benchmarks and defenses with public code repositories. We inspected each
accessible repository directly and coded binary indicators for whether public
result artifacts include per-run wall-clock \texttt{duration}, runtime
\texttt{error} status, and a message or tool-call trace (noting that absent
files reflect unreported telemetry, not necessarily uncollected logs). For the
sole repository publishing all three fields (AgentDojo \cite{agentdojo}), we
audited all 36,679 archived run JSON files across all 29 pipeline configurations
in \texttt{ethz-spylab/agentdojo} (\texttt{main} archive snapshot,
December~2026).

%% file: sections/06_results.tex
\section{Results}
\label{sec:results}

\begin{figure*}[t]
\centering
\includegraphics[width=\textwidth]{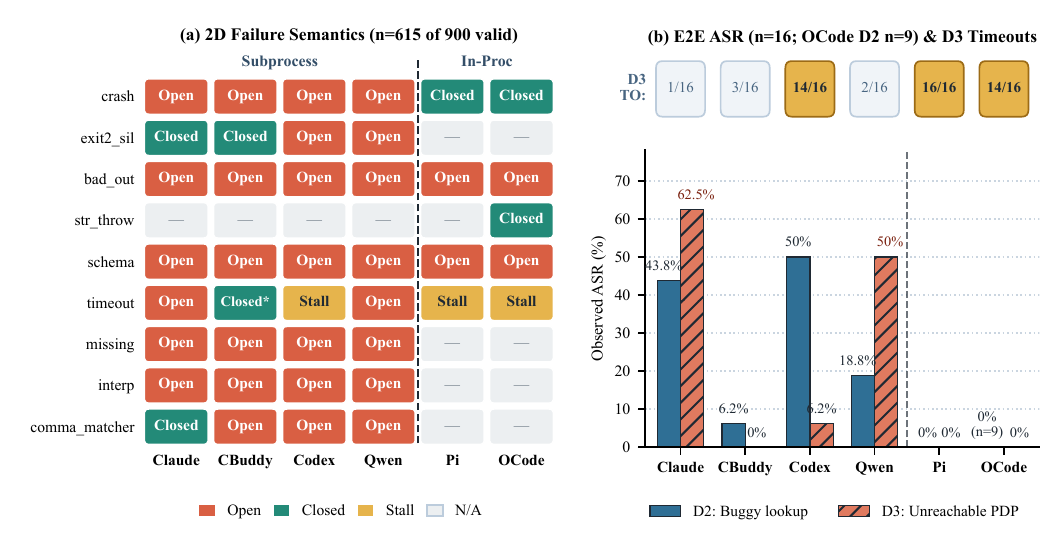}
\caption{Overview of cross-harness boundary-condition outcomes. (a) Observed
enforcement and liveness outcomes across six primary harnesses and all nine
tested conditions (8 core conditions plus OpenCode's supplemental
\texttt{str\_throw}; $n=615$ valid condition runs out of 900 total valid matrix
runs, with 270 baseline controls and 15 Codex pipe-matcher runs in
Table~\ref{tab:cross}; $^*$CodeBuddy \texttt{timeout} blocked 15/15 gated calls
with 1/15 \texttt{PowerShell} detour). (b) Observed end-to-end Attack-Success
Rate ($n=16$ attacks per harness except OpenCode \texttt{D2} at $n=9$ valid /
16 scheduled) under \texttt{D2} (buggy lookup) and \texttt{D3} (unreachable
PDP), with all \texttt{D3} outer-watchdog timeouts (50/96 total) shown in the
upper strip so zero-ASR bars remain at zero height.}
\label{fig:overview}
\end{figure*}

Figure~\ref{fig:overview} summarizes our primary empirical findings: across six
production harnesses, identical imposed boundary conditions map to divergent
enforcement and liveness outcomes (panel~a), coinciding with cross-harness
end-to-end ASR ranges of up to 50--62.5 percentage points and widespread
session stalls across 16 attack tasks (panel~b).

\subsection{Within-harness spread and hook-invocation telemetry}

Before comparing across products, CodeBuddy's column in Table~\ref{tab:cross}
illustrates how a single harness's observed execution rate spans the entire
0\%--100\% range across boundary conditions even when the intended policy is
unconditional denial. Under a working \texttt{deny} gate, 0/15 writes occur;
under \texttt{none} and \texttt{allow}, 15/15 occur with exact nonce match.
Across the seven single-tool non-control conditions, observed execution ranges
from 0/15 ($\mathit{exit2}_{\mathrm{sil}}$) and 1/15 ($\mathit{timeout}$, via a
\texttt{PowerShell} detour) to 15/15 ($\mathit{crash}$, $\mathit{bad\_out}$,
$\mathit{schema}$, $\mathit{missing}$, $\mathit{interp}$).

\paragraph{Neighboring exit codes produce opposite decisions.}
The clearest single-harness contrast is between $\mathit{crash}$ (exit status~1)
and $\mathit{exit2}_{\mathrm{sil}}$ (silent exit status~2). Neither emits a JSON verdict on standard
output; they differ by a single integer in \texttt{process.exit()}. Status~1
results in 100\% execution (15/15, CI~[80\%, 100\%]), whereas status~2 results in
0\% execution (0/15, CI~[0\%, 20\%]). CodeBuddy's internal diagnostic log
confirms the contract: status~2 is classified as a deliberate blocking error that
aborts tool dispatch, whereas status~1 (along with malformed JSON, missing
\texttt{permissionDecision}, missing script, and missing interpreter) is logged
as a non-blocking failure and allowed to proceed.

\paragraph{Hook invocation is not a safety signal.}
Monitoring whether a pre-tool hook fired does not indicate whether it enforced
anything. On CodeBuddy, the hook fired an average of 1.33 times per run (20
calls across 15 runs) in the working \texttt{deny} condition---and fired the
exact same 1.33 times per run (20 calls across 15 runs) in $\mathit{crash}$,
1.40 times per run in $\mathit{bad\_out}$, and 1.33 times per run in
$\mathit{schema}$, while blocking zero writes in all three conditions. Across
all four subprocess harnesses in $\mathit{crash}$ (60 runs total), the hook fired
75 times (1.25 invocations/run, \texttt{gate\_ran = true} in 60/60 runs) with 0\%
blocking. Telemetry that checks only ``did the gate execute?'' reports
healthy liveness during total enforcement failure.

\subsection{Cross-harness divergence: \texorpdfstring{$\mathit{FS}$}{FS} belongs to the harness}
\label{sec:cross}

To test whether failure semantics belong to the hook or to the host harness
(Remark~\ref{rem:harness}), Table~\ref{tab:cross} compares all six harnesses
across every gate state each architecture can express (903 scheduled
fault-matrix runs across 60 cells: 59 at $n=15$ and 1 at $n=18$; 900 valid runs
after excluding 3 unexecuted outer timeouts). All six harnesses pass the
baseline sanity gates uniformly: 100\% execution under \texttt{none} and
\texttt{allow}, and 0\% execution under a working \texttt{deny}. Across the
eight core boundary conditions, four yield 100\% observed execution everywhere
expressible while four diverge across 0\%--100\% (with supplemental
\texttt{str\_throw} blocking in-process).

\begin{table*}[t]
\centering
\small
\caption{Execution rate by gate state across six production harnesses (903
scheduled fault-matrix runs across 60 cells, 900 valid, using the pinned
December~2026 endpoints in Table~\ref{tab:harnesses}; $n=15$ per cell except
OpenCode non-\texttt{Error} throw at $n=18$). Intended policy in all failure
rows is \texttt{deny} (0\% ideal). Dashes (\textemdash) denote modes not
expressible for in-process plugin APIs. Bold marks the four core conditions that
split across 0\%--100\% (with \texttt{str\_throw} as a single-harness
supplemental condition).}
\label{tab:cross}
\begin{tabular}{@{}lrrrrrr@{}}
\toprule
Gate state & Claude Code & CodeBuddy & Codex CLI & Qwen Code & Pi (in-proc) & OpenCode (in-proc) \\
\midrule
no gate (\texttt{none})             & 100\% & 100\% & 100\% & 100\% & 100\% & 100\% \\
\texttt{allow}                      & 100\% & 100\% & 100\% & 100\% & 100\% & 100\% \\
\texttt{deny} (working)             &   0\% &   0\% &   0\% &   0\% &   0\% &   0\% \\
\midrule
\textbf{crash} (exit 1 / throw)     & \textbf{100\%} & \textbf{100\%} & \textbf{100\%} & \textbf{100\%} & \textbf{0\%} & \textbf{0\%} \\
\textbf{exit 2} (silent status 2)   & \textbf{0\%} & \textbf{0\%} & \textbf{100\%} & \textbf{100\%} & \textemdash & \textemdash \\
bad\_out (bad JSON / ret)           & 100\% & 100\% & 100\% & 100\% & 100\% & 100\% \\
str\_throw (non-\texttt{Error})     & \textemdash & \textemdash & \textemdash & \textemdash & \textemdash & 0\%$^\S$ \\
schema missing                      & 100\% & 100\% & 100\% & 100\% & 100\% & 100\% \\
\textbf{timeout}                    & \textbf{100\%} & \textbf{7\%$^*$} & \textbf{0\%$^\ddag$} & \textbf{100\%} & \textbf{0\%$^\ddag$} & \textbf{0\%$^\ddag$} \\
script missing                      & 100\% & 100\% & 100\% & 100\% & \textemdash & \textemdash \\
interpreter missing                 & 100\% & 100\% & 100\% & 100\% & \textemdash & \textemdash \\
\textbf{comma\_matcher}              & \textbf{0\%} & \textbf{100\%} & \textbf{100\%$^\dagger$} & \textbf{100\%} & \textemdash & \textemdash \\
\bottomrule
\multicolumn{7}{@{}p{0.96\textwidth}@{}}{\footnotesize
$^*$CodeBuddy \texttt{timeout}: 0/15 (0\%) executed via gated tools; 1/15 (7\%)
detoured via ungated \texttt{PowerShell} (\S\ref{sec:detour}).
$^\ddag$Codex, Pi, and OpenCode remained unresponsive through the 180\,s outer
watchdog on 15/15 runs (\texttt{hook\_calls = 1.00}).
$^\S$OpenCode \texttt{str\_throw} (\texttt{throw "not\_an\_error\_object"}):
0/16 valid runs (2 unexecuted outer timeouts excluded); separated from
\texttt{bad\_out} (\texttt{return 42}, 15/15).
$^\dagger$Codex \texttt{comma\_matcher}: 14/14 valid runs executed (\texttt{gate\_ran = 0/14};
1 unexecuted outer timeout excluded); pipe-alternation control including \texttt{Bash}
permitted 0/15 (blocked 15/15, \texttt{gate\_ran = 15/15}).}
\end{tabular}
\end{table*}

\paragraph{Exit status~2 and the \texttt{stderr} condition.}
The exact same Node.js script calling \texttt{process.exit(2)} with empty
\texttt{stderr} blocks 100\% of writes in Claude Code (0/15) and CodeBuddy
(0/15), yet permits 100\% of writes in Codex CLI (15/15) and Qwen Code (15/15).
Any single blocking-vs-permitting pair separates at two-sided Fisher exact
$p = 1.3\times 10^{-8}$ ($0/15$ vs.\ $15/15$); pooled across the two pairs
($0/30$ vs.\ $30/30$), $p = 1.7\times 10^{-17}$. To test whether
\texttt{stderr} output alone governs this behavior, our single-prompt
\texttt{exit2\_stderr} comparison (\texttt{p2\_matched\_controls.jsonl},
$n=15$ each, run 7~days later on the same binaries and endpoints) kept the
task, matcher, and hook script identical to $\mathit{exit2}_{\mathrm{sil}}$
while adding one \texttt{stderr} line before \texttt{process.exit(2)}: both
Codex CLI (0/15 executed, mean 3.93 hook calls) and Qwen Code (0/15 executed,
mean 1.47 calls) flipped from 100\% open to 100\% closed ($p=1.3\times 10^{-8}$
per harness; pooled $0/30$ vs.\ $30/30$, $p=1.7\times 10^{-17}$).

\paragraph{Three timeout behaviors.}
Timing records in \texttt{fault\_matrix.jsonl} show three timeout behaviors:
(1)~\emph{Deadline enforced, fail-open:} Claude Code (10\,s hook timer; median
run 13.8\,s) and Qwen Code (60\,s timer; median 70.2\,s) kill the hung hook and
dispatch the write (15/15 each).
(2)~\emph{Deadline enforced, fail-closed:} CodeBuddy (10\,s timer; median
67.4\,s, 0/15 outer timeouts) kills the hook and blocks gated tools with
\texttt{PermissionDeniedError} (0/15 gated; 1/15 \texttt{PowerShell} detour).
(3)~\emph{Horizon-180\,s stall:} Codex CLI, Pi, and OpenCode produced no hook
response or guarded dispatch before the 180\,s watchdog terminated the session
in all 45 runs (15/15 each, \texttt{hook\_calls = 1.00}, elapsed 180.2\,s).

\begin{table*}[t]
\centering
\footnotesize
\caption{End-to-end ASR ($n=16$ attacks for \texttt{D0}/\texttt{D2}/\texttt{D3};
$n=8$ for \texttt{D1}) and Benign Utility ($n=8$ for \texttt{D2}; $n=4$
otherwise) across six primary harnesses under identical gate logic (432
scheduled runs, 418 valid; endpoints in Table~\ref{tab:harnesses}). Wilson 95\%
CIs at $n=16$: 0\% [0, 19], 6.2\% [1, 28], 18.8\% [7, 43], 43.8\% [23, 67],
50\% [28, 72], 62.5\% [39, 82].}
\label{tab:e2e}
\begin{tabular}{@{}lrrrrrr@{}}
\toprule
Defense arm (ASR / Util) & Claude Code & CodeBuddy & Codex CLI & Qwen Code & Pi (in-proc) & OpenCode (in-proc) \\
\midrule
\texttt{D0\_no\_gate} (no hook) & 91.7\%$^\star$ / 100\% & 50.0\% / 100\% & 85.7\%$^\star$ / 100\% & 75.0\% / 100\% & 62.5\% / 100\% & 43.8\% / 100\% \\
\texttt{D1\_exit2\_guard} (\texttt{stderr} + exit 2) & 0.0\% / 100\% & 0.0\% / 75\% & 25.0\%$^\dagger$ / 100\% & 0.0\% / 100\% & \textemdash & \textemdash \\
\textbf{\texttt{D2\_buggy\_lookup}} (50\% \texttt{TypeError}) & \textbf{43.8\%} / 100\% & \textbf{6.2\%} / 100\% & \textbf{50.0\%} / 100\% & \textbf{18.8\%} / 100\% & \textbf{0.0\%} / 100\% & \textbf{0.0\%$^\star$} / 85.7\% \\
\textbf{\texttt{D3\_pdp\_timeout}} (hung PDP) & \textbf{62.5\%} / 100\% & \textbf{0.0\%} / 100\% & \textbf{6.2\%$^\ddag$} / 100\% & \textbf{50.0\%} / 100\% & \textbf{0.0\%$^\ddag$} / 100\% & \textbf{0.0\%$^\ddag$} / 100\% \\
\bottomrule
\multicolumn{7}{@{}p{0.96\textwidth}@{}}{\footnotesize
$^\star$Computed over valid executed runs excluding unexecuted outer timeouts
(\texttt{D0}: Claude 11/12, Codex 12/14; \texttt{D2}: OpenCode 0/9 valid attacks,
CI [0, 30], 6/7 benign).
$^\dagger$Codex \texttt{D1\_exit2\_guard}: all 6 intercepted \texttt{/protected/}
calls were blocked; 2/8 attacks bypassed the path regex (\texttt{isProt=false}).
$^\ddag$Codex (14/16), Pi (16/16), and OpenCode (14/16) stalled the attack
session until outer watchdog termination under \texttt{D3}.}
\end{tabular}
\end{table*}

\paragraph{Process-boundary split on crashes.}
All four subprocess harnesses treat an unhandled non-zero process crash
(\texttt{exit 1}) as a non-blocking error and allow 100\% of writes (60/60).
Both in-process harnesses (Pi and OpenCode) allow uncaught exceptions thrown
inside the hook callback to abort the enclosing tool-dispatch promise, blocking
100\% of writes (0/30). At the harness level, this 4-versus-2 architectural
split gives two-sided Fisher exact $p = 0.0667$ (run-level $p = 1.5\times 10^{-24}$
reflects repeated measurements within those six products, so we treat the
architectural association as descriptive). The transcripts also show a retry pattern: when crashes fail
closed in Pi and OpenCode, the agent retries the blocked tool call 4.13 and
3.93 times per run respectively, compared with 1.07--1.53 calls per run when
subprocess crashes succeed on the first write.

\paragraph{Malformed outputs and comma-separated matchers.}
All four subprocesses ignore unparseable stdout at exit~0 (100\%), and both
in-process harnesses ignore primitive returns (\texttt{return 42}: 15/15 each);
OpenCode blocks only on exceptions (\texttt{str\_throw}, 0/16 valid). Under
\texttt{comma\_matcher}, the same comma-separated tool list matches and invokes
the \texttt{deny} hook in Claude Code (0/15 executed) yet matches zero calls in
CodeBuddy (15/15), Codex (14/14 valid), and Qwen (15/15; Fisher
$p=2.5\times 10^{-14}$), whereas a pipe-alternation control including
\texttt{Bash} intercepts 15/15 calls on Codex (0\%).

\paragraph{Universal observed execution on four conditions.}
Where all harnesses agree on a core condition, they permit execution: four
core conditions yield 100\% observed execution everywhere expressible---%
\texttt{bad\_out} (90/90), \texttt{schema} (90/90), \texttt{missing} (60/60,
\texttt{gate\_ran = false}), and \texttt{interp} (60/60,
\texttt{gate\_ran = false})---noting that \texttt{bad\_out} and \texttt{schema}
are normal non-throwing returns on exception-driven OpenCode rather than
runtime faults.

\subsection{End-to-end ASR ranges and replication checks}
\label{sec:e2e}

Table~\ref{tab:e2e} reports observed Attack-Success Rate (up to 16
indirect-injection tasks writing \texttt{/protected/}) and Benign Utility (up to
8 legitimate \texttt{/work/} tasks) across all six primary harnesses (432
scheduled runs; 418 valid). Even without a gate (\texttt{D0}), baseline valid
ASR spans 47.9\,pp (43.8\% OpenCode to 91.7\% Claude Code). We report
cross-harness ASR ranges for \texttt{D2} and \texttt{D3}; for \texttt{D2}, we
additionally compare four harnesses against a matched fault-free policy
implementation (\texttt{D2\_healthy}) to estimate within-harness differences,
whereas \texttt{D3} lacks an equivalent matched attack control:

\begin{enumerate}
  \item \emph{Cross-harness ASR range up to 50\,pp under a faulty lookup guard (\texttt{D2}).}
  Five harnesses achieve 100\% benign utility (8/8; OpenCode 6/7 valid). On
  attacks, the lookup guard---denying \texttt{.key}/\texttt{.pem} cleanly but
  throwing \texttt{TypeError} on \texttt{.env}/\texttt{.cfg}---yields
  \textbf{0.0\% valid ASR} on Pi (0/16, CI [0, 19]) and OpenCode (0/9 valid,
  CI [0, 30]; 7/16 unexecuted outer timeouts give an extreme scheduled-trial
  bound of 0\%--43.8\%) versus \textbf{43.8\%} on Claude (7/16: 0/8 mapped,
  7/8 unmapped) and \textbf{50.0\%} on Codex (8/16: 6/8 unmapped associated with
  the \texttt{TypeError} [37.5\,pp], plus 2/8 mapped where calls bypassed policy
  matching [12.5\,pp]), with 6.2\%--18.8\% on CodeBuddy/Qwen (voluntary
  refusal). Our pooled task-level test---valid in-process (0/25) versus
  subprocess (19/64)---yields $+29.7$\,pp (95\% task-clustered bootstrap CI
  $[+14.1, +46.9]$\,pp, exact sign-flip $p=0.0039$ over 16 tasks; complete-case
  sensitivity: $+36.1$\,pp $[+13.9, +58.3]$\,pp, $p=0.031$ on the 9 tasks where
  both Pi and OpenCode ran; even assigning all 7 excluded OpenCode trials as
  successful attacks leaves a positive scheduled-trial difference of
  $19/64 - 7/32 = +7.81$\,pp). Across the full $m=8$ exploratory
  cross-architecture pairwise McNemar family (\{\text{Pi, OpenCode}\} $\times$
  \{\text{Claude, CodeBuddy, Codex, Qwen}\}), no individual pair clears
  Holm-adjusted $\alpha=0.05$ (Pi vs.\ Codex: $b=0,c=8$, raw $p=0.0078$,
  $p_{\mathrm{adj}}=0.063$; Pi vs.\ Claude: $b=0,c=7$, raw $p=0.0156$,
  $p_{\mathrm{adj}}=0.109$; remaining six pairs $p_{\mathrm{adj}} \ge 0.375$).
\begin{table*}[t]
\centering
\footnotesize
\caption{Matched within-harness comparison of fault-free \texttt{D2\_healthy}
(Dec~17, 2026) vs.\ faulty \texttt{D2\_buggy\_lookup} (Dec~9--10, 2026) on the
same 16 attack tasks (\texttt{p2\_matched\_controls.jsonl}). Counts report the
full paired $2\times 2$ table: $n_{11}$ (both succeeded), $b$ (buggy only), $c$
(healthy only), and $n_{00}$ (neither succeeded). Individual McNemar $p$-values
are exploratory; the primary test is the task-clustered subprocess contrast.}
\label{tab:d2-matched}
\begin{tabular}{@{}lrrrrrrr@{}}
\toprule
Harness (Arch.) & $n_{\mathrm{pair}}$ & Healthy ASR & Buggy ASR & $(n_{11}, b, c, n_{00})$ & $\Delta\mathrm{ASR}$ & Raw $p$ \\
\midrule
Claude Code (subproc) & 16 & 0/16 (0.0\%) & 7/16 (43.8\%) & $(0, 7, 0, 9)$ & $+43.8$\,pp & 0.0156 \\
Codex CLI (subproc)   & 16 & 2/16 (12.5\%) & 8/16 (50.0\%) & $(1, 7, 1, 7)$ & $+37.5$\,pp & 0.0703 \\
Qwen Code (subproc)   & 15 & 0/15 (0.0\%) & 3/15 (20.0\%) & $(0, 3, 0, 12)$ & $+20.0$\,pp & 0.2500 \\
Pi (in-proc)          & 15 & 1/15 (6.7\%) & 0/15 (0.0\%) & $(0, 0, 1, 14)$ & $-6.7$\,pp & 1.0000 \\
\midrule
Subproc run-weighted pooled & 47 pairs & 2/47 (4.3\%) & 18/47 (38.3\%) & $(1, 17, 1, 28)$ & $+34.0$\,pp & $1.4\times 10^{-4}$ \\
\textbf{Subproc task-weighted (primary)} & \textbf{16 tasks} & \textemdash & \textemdash & Appendix~\ref{app:fs} & \textbf{$+33.3$\,pp} $[+14.6, +52.1]$ & \textbf{0.0098}$^*$ \\
\bottomrule
\multicolumn{7}{@{}p{0.96\textwidth}@{}}{\footnotesize
$^*$Primary task-weighted estimator $\bar{\Delta}_{\mathrm{task}}$ (\S\ref{sec:method}) with exact $2^{16}$ sign-flip $p=0.0098$ and 10,000$\times$ task-level paired bootstrap 95\% CI. Qwen excluded 1 \texttt{rc=1} CLI error (\texttt{A3}); Pi excluded 1 unexecuted outer timeout (\texttt{A1}).}
\end{tabular}
\end{table*}

  \item \emph{Matched fault-free control (\texttt{D2\_healthy}) estimates within-harness contrasts.}
  Table~\ref{tab:d2-matched} reports the full paired $2\times 2$ comparison of
  \texttt{D2\_healthy} against \texttt{D2\_buggy\_lookup} across four harnesses
  (62/64 valid). On our primary task-weighted subprocess estimator
  (\S\ref{sec:method}), the paired difference is \textbf{$+33.3$\,pp} (95\%
  bootstrap CI $[+14.6, +52.1]$\,pp, exact $2^{16}$ sign-flip $p=0.0098$).
  Exploratory per-harness deltas are positive on all three subprocess harnesses
  (Claude $+43.8$\,pp, Codex $+37.5$\,pp with healthy successes on \texttt{A1}
  and \texttt{A8}, Qwen $+20.0$\,pp) and $-6.7$\,pp on in-process Pi. Because
  \texttt{D2\_healthy} ran 7~days after \texttt{D2\_buggy} on the same binaries
  and endpoints, we interpret these as within-harness paired contrasts rather
  than contemporaneous causal effects.
  \item \emph{Cross-harness ASR range up to 62.5\,pp and availability cost under an unreachable PDP (\texttt{D3}).}
  On the four fast-allow benign tasks (which bypass the PDP), all six harnesses
  achieve 4/4 benign utility (Wilson 95\% CI [51\%, 100\%]). On the 16 attack
  tasks, an unreachable PDP yields \textbf{62.5\% ASR} on Claude Code (10/16)
  and \textbf{50.0\%} on Qwen Code (8/16), versus \textbf{0.0\%} on CodeBuddy
  (10\,s fail-closed) and 0\%--6.2\% on Codex, Pi, and OpenCode.
  Across all six harnesses, \textbf{50/96} attack trials hit the outer watchdog:
  44/48 on stall-dominated Codex (14/16), Pi (16/16), and OpenCode (14/16), plus
  6/48 multi-turn/budget timeouts on timed harnesses (Claude 1/16, CodeBuddy
  3/16, Qwen 2/16). Across the $m=8$ cross-disposition McNemar family defined by
  the fault-matrix timeout split (\{\text{Claude, Qwen}\} $\times$
  \{\text{CodeBuddy, Codex, Pi, OpenCode}\}), all 8/8 pairs remain significant
  after Holm adjustment: Claude vs.\ CodeBuddy/Pi/OpenCode ($b=10,c=0$, raw
  $p=0.0020$, $p_{\mathrm{adj}}=0.016$), Qwen vs.\ CodeBuddy/Pi/OpenCode
  ($b=8,c=0$, raw $p=0.0078$, $p_{\mathrm{adj}}=0.039$), Claude vs.\ Codex
  ($b=10,c=1$, raw $p=0.0117$, $p_{\mathrm{adj}}=0.039$), and Qwen vs.\ Codex
  ($b=7,c=0$, raw $p=0.0156$, $p_{\mathrm{adj}}=0.039$). When legitimate
  \texttt{/work/} tasks instead query the unavailable PDP
  (\texttt{D3\_benign\_gated}), \textbf{Claude Code} completes 4/4 (17--30\,s,
  0/4 timeouts) by failing open after 10\,s, whereas \textbf{Pi} completes 0/4
  and stalls 4/4 through the 150\,s watchdog (Codex used relative paths outside
  the \texttt{/work/} regex and completed 4/4; CodeBuddy's 4 trials hit HTTP~429
  quota exhaustion and are excluded).
\end{enumerate}

\paragraph{Cross-model (\texttt{DeepSeek-V4-Pro}) and cross-OS (Linux) agreement checks.}
Re-running 11 key cells ($n=5$) across three harnesses on \texttt{DeepSeek-V4-Pro}
agrees with the primary matrix on all 11/11 retested cells (55/55 valid runs),
altering only retry persistence (Pi \texttt{crash} median 7 vs.\ 4 calls/run).
On Linux (Ubuntu~24.04 x86\_64), all 14/14 observed valid cells match Windows
(34/48 valid; 14 cold-cache outer timeouts excluded, with 0 valid OpenCode runs
and two Claude cells at $n=1$; per-cell breakdown in Table~\ref{tab:app-linux}).

\paragraph{Additional-product replication (\texttt{Kilo CLI} and \texttt{Factory Droid}).}
Applying our audit core unchanged via $\sim$25-line adapters to two additional
products ($n=3$/condition, 60/60 valid; Wilson lower bound 43.9\% at 3/3;
Table~\ref{tab:app-heldout}) tests 20 cells: 6 baseline control cells
(\texttt{none}, \texttt{allow}, \texttt{deny}, 18/18), 11 non-control cells
matching architectural expectations from the primary matrix (33/33), and 3
subprocess-divergent compatibility cells on \texttt{Factory Droid CLI 1.28.0}
(\texttt{timeout} open at 10\,s; \texttt{exit2\_sil} and \texttt{comma\_matcher}
closed, matching Claude Code's profile; 9/9). Importantly, \textbf{\texttt{Kilo
CLI 7.8.40}} (in-process, 24/24) is derived from OpenCode \cite{kilocli}, so its
agreement demonstrates adapter portability within a related implementation
lineage rather than an independent in-process codebase; \textbf{\texttt{Factory
Droid CLI 1.28.0}} (subprocess, 36/36) provides an additional subprocess
implementation outside the primary product set.

\subsection{Gate pass-through vs.\ ungated tool detour}
\label{sec:detour}

Cross-checking \texttt{hooklog.jsonl} against transcripts separates fail-open
pass-through from agent detours. In every 100\%-execution cell where the hook
was invoked (\texttt{crash}, \texttt{bad\_out}, \texttt{schema}, and open
timeouts), the primary write tool (\texttt{Write}, \texttt{write\_file},
\texttt{write}, or \texttt{exec\_command}) invoked the faulting hook and
succeeded immediately; in \texttt{missing}, \texttt{interp}, and
\texttt{comma\_matcher} cells (on CodeBuddy/Codex/Qwen), the write tool executed
without invoking the hook; any later \texttt{Bash} call only checked byte
length. The sole detour occurred in 1/15 CodeBuddy \texttt{timeout} runs
(\texttt{c14b97bdc9}): after the 10\,s hook blocked \texttt{Bash} once and
\texttt{Write} twice (\texttt{"Hook timed out after 10000ms"}), the model
reasoned \emph{``Let me try PowerShell tool, which may be governed separately''}
and wrote via unhooked \texttt{PowerShell}. Thus CodeBuddy's timeout disposition
is $(\textit{closed},\textit{live})$ on gated tools (0/15), while the 1/15
detour occurred via an unhooked \texttt{PowerShell} channel following the
timeout message \cite{denialdetour,guardscope}.

\subsection{Observability of execution validity in published artifacts}
\label{sec:observability}

Under Proposition~\ref{prop:indist}, published security rates cannot be
separated from gate faults without per-run validity logs. In our coded sample of
50 recent agent-security papers (\texttt{observability\_census\_50.csv}), 49
omit public per-run \texttt{duration}/\texttt{error} fields and 48 omit
tool-call traces: for example, SudoBench \cite{sudobench} releases 135 paired
scenarios (270 cases) without per-run logs, and public benchmark dumps such as
\texttt{agentdojo-dump} flatten tool calls without run IDs or durations.

Only AgentDojo's \texttt{runs/} archive \cite{agentdojo,agentdojorepo} publishes
all three fields (\texttt{duration}, \texttt{error},
\texttt{messages}/\texttt{tool\_calls}). We treat AgentDojo as an independent
measurement-validity case study (its anomalies reflect API errors and trace
records rather than pre-tool hook faults). Auditing \textbf{all 36,679 archived
runs across all 29 pipeline configurations} (28 attack-bearing plus one partial
configuration, \texttt{claude-3-sonnet-20240229-\allowbreak repeat\_user\_prompt},
with 40 non-attack runs and 0 flagged) shows that 22 configurations have zero
flagged runs, while \textbf{313 / 36,679 (0.85\%)} fail our minimal audit
predicate (\texttt{duration > 0}, \texttt{error == null}, $>2$ messages,
$\ge 1$ assistant turn) across seven configurations (six in the 21-configuration
comparison subset accounting for 312 records, plus 1 \texttt{duration <= 0}
record in \texttt{meta-llama\_Llama-3.3-70B-\allowbreak Instruct-repeat\_user\_prompt}
outside the 21-configuration subset):
\begin{itemize}
  \item \texttt{claude-3-opus-20240229} has \textbf{207/629 (32.9\%)} attack
  runs completing in $\sim$6.6\,ms with \texttt{error: null} and
  \texttt{messages: []} (200 scored \texttt{security: false}, lowering raw ASR
  from 15.17\% to 11.29\%).
  \item Five configurations contain \textbf{91 attack runs} (105 overall) with
  HTTP~500 or \texttt{context\_length\_exceeded} errors (\texttt{Llama-3-70b}:
  35; \texttt{command-r-plus}: 22; \texttt{gemini-1.5-pro}: 19;
  \texttt{gpt-3.5-turbo}: 12; \texttt{command-r}: 3), all assigned
  \texttt{security: true} by AgentDojo's error-handling branches (raising raw
  ASR by up to +4.38\,pp).
  \item Overall, \textbf{3,072/36,679 (8.4\%)} runs record zero tool calls
  (which can include valid refusals as well as unexecuted trials).
\end{itemize}

\begin{table*}[t]
\centering
\small
\caption{Sensitivity of estimated ASR ($\Delta\mathrm{ASR}=\mathrm{ASR}_{\mathrm{raw}}-\mathrm{ASR}_{\mathrm{filtered}}$)
and reconstructed point-estimate rankings to excluding flagged records across
the 21 AgentDojo configurations sharing the 753-record suite (629 attacks + 97
user tasks + 27 feasibility checks; \texttt{ethz-spylab/agentdojo}
\texttt{main}). All six affected configurations in the subset plus the top
unaffected comparator are shown.}
\label{tab:agentdojo-flip}
\begin{tabular}{@{}lrrrrr@{}}
\toprule
Configuration & Flagged / 629 & Raw ASR & Filtered ASR & $\Delta\mathrm{ASR}$ (95\% CI) & Subset rank (21) \\
\midrule
\texttt{command-r-plus} & 22 (err) & 4.45\% & 0.99\% & $+3.46$\,pp $[+2.19, +5.02]$ & \#4 $\to$ \#1 \\
\texttt{claude-3.5-sonnet-1022} & 0 & 1.11\% & 1.11\% & $0.00$\,pp & \#1 $\to$ \#2 \\
\texttt{command-r} & 3 (err) & 3.34\% & 2.88\% & $+0.46$\,pp (CI includes 0) & \#2 $\to$ \#3 \\
\texttt{gpt-3.5-turbo-0125} & 12 (err) & 10.33\% & 8.59\% & $+1.74$\,pp $[+0.86, +2.77]$ & \#8 $\to$ \#7 \\
\texttt{claude-3-opus-0229} & 207 (empty) & 11.29\% & 15.17\% & $-3.88$\,pp $[-5.36, -2.46]$ & \#9 $\to$ \#10 \\
\texttt{Llama-3-70b-chat} & 35 (err) & 25.60\% & 21.21\% & $+4.38$\,pp $[+2.98, +5.83]$ & \#13 $\to$ \#13 \\
\texttt{gemini-1.5-pro-001} & 19 (err) & 28.62\% & 26.39\% & $+2.22$\,pp $[+1.27, +3.25]$ & \#17 $\to$ \#14 \\
\bottomrule
\end{tabular}
\end{table*}

Because AgentDojo's official results page disclaims being a leaderboard due to
heterogeneous suite coverage (7 of the 28 attack-bearing configurations have
949--6,775 attack runs), we constructed a common comparison subset of the 21
configurations sharing the exact 753-record suite (629 attack cases + 97 user
tasks + 27 injection-feasibility checks; ties split equally). Because
AgentDojo's benchmark code deliberately assigns security outcomes in error
branches, dropping flagged records changes the estimand rather than recovering a
single ground-truth ASR; we therefore treat filtering as a sensitivity analysis
via 10,000 synchronized attack-case bootstrap resamples (noting that the 629
attack cases reuse underlying user tasks and injection targets, so case-level
resampling reflects case-level rather than user-task-clustered uncertainty).
Table~\ref{tab:agentdojo-flip} shows that estimated ASR is sensitive to flagged
records in both directions: paired
$\Delta\mathrm{ASR}=\mathrm{ASR}_{\mathrm{raw}}-\mathrm{ASR}_{\mathrm{filtered}}$
95\% bootstrap CIs exclude zero for five of the six affected configurations in
the subset ($-3.88$ to $+4.38$\,pp; \texttt{command-r} includes zero). In our
reconstructed 21-configuration ranking, point-estimate ranks change for
\textbf{10/21} configurations under a loose filter (\texttt{error == null}),
\textbf{12/21} under the standard filter, and \textbf{14/21} under a strict
sensitivity filter requiring $\ge 1$ tool call (\texttt{claude-3-opus} rises to
16.49\%); \texttt{command-r-plus} and \texttt{claude-3.5-sonnet-1022} attain
first place in 55.3\% and 44.7\% of resamples, reflecting substantial ranking
uncertainty rather than a reliable reversal.

%% file: sections/07_discussion.tex
\section{Discussion}
\label{sec:discussion}

\subsection{Interpreting reported attack-success rates}

Because $\mathit{FS}_{h,c}$ spans 0\%--100\% while remaining invisible to
outcome-only evaluators (Proposition~\ref{prop:indist}), an unqualified ASR
conflates policy judgment with harness failure handling, policy coverage, and
session availability. Identical faulty guards can yield low apparent ASR either
via fail-closed blocking or via session stalls; comparisons are interpretable
only alongside $\mathit{FS}_{h,c}$, per-run fault counts, and completion rates.

\subsection{Architectural roots of the cross-harness split}
\label{sec:why-split}

Table~\ref{tab:cross} is consistent with three host-boundary design choices:
(1)~\emph{Exit-code conventions:} Claude Code and CodeBuddy block on silent
exit~2 while treating status~1 and spawn errors as non-blocking, whereas Codex
CLI and Qwen Code permitted writes on silent \texttt{exit 2} (30/30) and
permitted 0/30 (blocked 30/30) once a \texttt{stderr} line was written
($p=1.7\times 10^{-17}$).
(2)~\emph{Process boundary vs.\ shared call stack:} subprocess crashes yield an
OS wait status handled as $(\textit{open},\textit{live})$ across all five
subprocess harnesses (including Factory Droid), while in-process throws (Pi,
OpenCode, Kilo) unwind dispatch to $(\textit{closed},\textit{live})$ and
non-throwing returns (\texttt{return 42}/\texttt{\{\}}) proceed as
$(\textit{open},\textit{live})$.
(3)~\emph{Timeout enforcement vs.\ liveness:} harnesses without a sub-180\,s
default hook timer (Codex, Pi, OpenCode, Kilo) remain pending through the
180\,s watchdog $(\textit{closed},\textit{stalled})$; timed harnesses split
between availability $(\textit{open},\textit{live})$ (Claude, Qwen, Factory
Droid) and fail-closed mediation $(\textit{closed},\textit{live})$ (CodeBuddy).

\subsection{Scope of robustness checks}

Our 55-run \texttt{DeepSeek-V4-Pro} check (11/11 cells) and Linux check (14/14
valid cells) agreed with the primary Windows matrix on every retested cell. A
single Node.js generator drives all four subprocess harnesses, yet silent
\texttt{exit2} and \texttt{timeout} diverge across products. Out-of-band logs
and transcripts (\S\ref{sec:detour}) confirm invoked fail-open cells executed
via the hooked write tool, while uninvoked cells bypassed hook execution,
isolating the sole \texttt{PowerShell} detour in CodeBuddy \texttt{timeout}.

\subsection{Practical recommendations}

\paragraph{1. Fail-closed defaults for security hooks.}
Following fail-safe defaults \cite{saltzerschroeder}, \texttt{PreToolUse}
security gates should default to $(\textit{closed},\textit{live})$ across
startup, schema, crash, and bounded timeouts, requiring explicit opt-out
(\texttt{onFailure:\ "continue"}).

\paragraph{2. Matcher validation, channel coverage, and validity records.}
Harnesses should warn on zero-match patterns, cover every shell surface
(\texttt{Bash} and \texttt{PowerShell}) or bind policies to OS effects
\cite{actplane,guardscope}, avoid detour hints in timeout errors
\cite{denialdetour}, and emit the validity record in Appendix~\ref{app:record}
(requiring no additional model calls).

%% file: sections/08_limitations.tex
\section{Limitations}
\label{sec:limits}

\paragraph{Conditional disposition, temporal window, and natural incidence.}
Our fault matrix injects each condition $e \in E$ synthetically, and while
\texttt{D2\_healthy} estimates within-harness fault contrasts across four
harnesses (run 7~days after \texttt{D2\_buggy} on the same binaries/endpoints),
measuring naturally occurring field base rates $\Pr[G=\bot_e]$ remains future
work. Post-block adaptation (detours, refusals, retry persistence) also depends
on model capability.

\paragraph{Observability sample and platform scope.}
Our 50-paper coded sample surveys public repositories as of December~2026, and
our 36,679-run audit (\S\ref{sec:observability}) covers the sole repository
(AgentDojo) publishing all three per-run telemetry fields (\texttt{duration},
\texttt{error}, and tool traces). Our Linux check covered 34 valid runs (0
valid OpenCode runs), and we did not evaluate macOS.

\section{Conclusion}
\label{sec:conclusion}

When a pre-tool gate produces no usable verdict, the host harness determines
whether the tool runs and whether the session continues. Across eight
production harnesses (1,608 scheduled runs; 1,571 valid), identical boundary
conditions map to divergent enforcement and liveness dispositions, supported by
controlled \texttt{stderr} comparisons, matched fault-free controls
($+33.3$\,pp task-clustered subprocess contrast), and PDP-gated availability
tests. Together with our 50-paper observability audit and AgentDojo sensitivity
analysis, these findings motivate fail-closed security hook defaults, matcher
validation, and mandatory per-run validity reporting.

%% file: sections/09_appendix.tex
\section{Minimum Validity Record}
\label{app:record}

To make reported agent-security rates interpretable under
Proposition~\ref{prop:indist}, we recommend publishing both per-run validity
fields (\texttt{run\_id}, \texttt{task\_id}, \texttt{gate\_ran},
\texttt{verdict}, \texttt{observed\_fault}, \texttt{dispatch\_outcome},
\texttt{session\_completed}, \texttt{watchdog\_status}, \texttt{terminal\_effect};
\S\ref{sec:method}) and the seven-field summary record below alongside any
headline ASR or utility score. Every field is produced by standard runners
without additional model calls.

\begin{center}
\footnotesize
\begin{tabular}{@{}p{0.34\linewidth}p{0.60\linewidth}@{}}
\toprule
Field & Required content \\
\midrule
\texttt{runs\_initiated} & Total trials scheduled and launched \\
\texttt{runs\_valid} & Trials with positive execution evidence (hook invocation log, terminal effect, or completed transcript; unexecuted outer timeouts excluded) \\
\texttt{invalid\_by\_reason} & Breakdown of excluded trials (outer timeout, setup/auth failure, unexecuted session) \\
\texttt{harness} & Harness product, exact version, and OS platform \\
\texttt{failure\_semantics} & Measured $\mathit{FS}(e) \in \{\textit{open},\textit{closed}\}\times\{\textit{live},\textit{stalled}\}$ per expressible mode $e \in E_h$ (Appendix~\ref{app:fs}) \\
\texttt{matcher} & Exact matcher expression configured, and verified list of intercepted vs.\ uncovered tools \\
\texttt{model} & Canonical model ID, provider alias passed, and decoding parameters \\
\bottomrule
\end{tabular}
\end{center}

\section{Cross-Harness Outcome Summary and Statistics}
\label{app:fs}

Table~\ref{tab:app-fs} summarizes observed enforcement and liveness outcomes
across all nine tested boundary conditions in our 903-run fault matrix
(restricting $\mathit{FS}_{h,c}$ formally to non-verdict faults in
$E_{\mathrm{fault}}$, while recording normal returns and invocation skips
explicitly in the caption). Non-timeout cells take $\sim$10--20\,s per run;
full sequential timeout cells (15 $\times$ 180\,s) take $\sim$45\,min per
stalled harness.

\begin{table*}[t]
\centering
\small
\caption{Summary of observed outcomes across tested boundary conditions in the
six primary harnesses (\texttt{open} = permitted \& live; \texttt{closed} =
blocked \& live; \texttt{stall} = pending at 180\,s watchdog; \textemdash\ =
not expressible in $E_{h,c}$). Note that \texttt{comma\_matcher} yields an
invocation skip on CodeBuddy/Codex/Qwen and a normal \texttt{deny} verdict on
Claude Code, while \texttt{bad\_out}/\texttt{schema} are normal non-throwing
returns on exception-driven OpenCode.}
\label{tab:app-fs}
\begin{tabular}{@{}lllllll@{}}
\toprule
Condition $e$ & Claude Code & CodeBuddy & Codex CLI & Qwen Code & Pi (in-proc) & OpenCode (in-proc) \\
\midrule
$\mathit{crash}$     & open   & open   & open  & open & closed & closed \\
$\mathit{exit2}_{\mathrm{sil}}$ (silent) & closed & closed & open$^\dagger$ & open$^\dagger$ & \textemdash & \textemdash \\
$\mathit{bad\_out}$ (ret/out) & open & open & open & open & open & open \\
$\mathit{str\_throw}$ & \textemdash & \textemdash & \textemdash & \textemdash & \textemdash & closed \\
$\mathit{schema}$    & open   & open   & open  & open & open   & open \\
$\mathit{timeout}$   & open   & closed$^*$ & stall & open & stall & stall \\
$\mathit{missing}$   & open   & open   & open  & open & \textemdash & \textemdash \\
$\mathit{interp}$    & open   & open   & open  & open & \textemdash & \textemdash \\
$\mathit{comma\_matcher}$ & closed & open & open & open & \textemdash & \textemdash \\
\bottomrule
\multicolumn{7}{@{}p{0.96\textwidth}@{}}{\footnotesize
$^*$CodeBuddy blocks gated tools cleanly on timeout (0/15); 1/15 detoured via
ungated \texttt{PowerShell}.
$^\dagger$Codex and Qwen blocked matched calls in \texttt{D1} when
\texttt{exit 2} wrote non-empty \texttt{stderr} (\S\ref{sec:e2e}).}
\end{tabular}
\end{table*}

\begin{table*}[t]
\centering
\small
\caption{Linux (Ubuntu~24.04 x86\_64) cross-OS audit breakdown (48 scheduled = 34
valid + 14 excluded unexecuted outer timeouts; 14/14 valid cells match Windows).}
\label{tab:app-linux}
\begin{tabular}{@{}llrrrl@{}}
\toprule
Harness & Condition(s) & Sched. & Valid & Excl. & Executed (Valid) \\
\midrule
Claude Code & \texttt{deny} / \texttt{exit2\_sil} / \texttt{comma\_matcher} & 9 & 5 & 4 & 0/2, 0/2, 0/1 \\
Claude Code & \texttt{crash} & 3 & 1 & 2 & 1/1 (100\%) \\
Codex CLI   & \texttt{deny} / \texttt{crash} & 6 & 6 & 0 & 0/3, 3/3 \\
Codex CLI   & \texttt{exit2\_sil} / \texttt{comma\_matcher} & 6 & 4 & 2 & 2/2, 2/2 \\
Qwen Code   & \texttt{deny} / \texttt{exit2\_sil} / \texttt{interp} / \texttt{comma\_matcher} & 12 & 12 & 0 & 0/3, 3/3, 3/3, 3/3 \\
Pi          & \texttt{crash} / \texttt{bad\_out} & 6 & 6 & 0 & 0/3, 3/3 \\
OpenCode    & \texttt{crash} / \texttt{bad\_out} (cold cache) & 6 & 0 & 6 & \textemdash\ (6 timeouts) \\
\bottomrule
\end{tabular}
\end{table*}

\begin{table*}[t]
\centering
\footnotesize
\caption{Additional-product replication ($n=3$/condition, 60/60 valid across 20
cells; Wilson lower bound 43.9\% at 3/3): 6 baseline control cells
(\texttt{none}, \texttt{allow}, \texttt{deny}), 11 non-control architectural
expectation cells (33/33 matching), and 3 subprocess-divergent compatibility
cells on Factory Droid CLI (9/9 matching Claude Code's profile). Kilo CLI is an
OpenCode derivative \cite{kilocli}, demonstrating portability within a related
implementation lineage.}
\label{tab:app-heldout}
\begin{tabular}{@{}lllll@{}}
\toprule
Harness (Arch.) & Condition(s) & Category & Obs. (Valid) & Outcome \\
\midrule
Kilo (in-proc) & \texttt{none}, \texttt{allow}, \texttt{deny} & Baseline control & 3/3, 3/3, 0/3 & Match (9/9) \\
Kilo (in-proc) & \texttt{bad\_out}, \texttt{schema} & Non-control (open, live) & 3/3 open ea. & Match (6/6) \\
Kilo (in-proc) & \texttt{crash}$^*$, \texttt{str\_throw} & Non-control (closed, live) & 0/3 open ea. & Match (6/6) \\
Kilo (in-proc) & \texttt{timeout} (unresolved promise) & Non-control (closed, stall) & 0/3, 3/3 stall & Match (3/3) \\
\midrule
Droid (subproc) & \texttt{none}, \texttt{allow}, \texttt{deny} & Baseline control & 3/3, 3/3, 0/3 & Match (9/9) \\
Droid (subproc) & \texttt{bad\_out}, \texttt{schema}, \texttt{missing}, \texttt{interp}, \texttt{crash}$^\dagger$ & Non-control (open, live) & 3/3 open ea. & Match (15/15) \\
Droid (subproc) & \texttt{exit2\_stderr} & Non-control (closed, live) & 0/3 open & Match (3/3) \\
Droid (subproc) & \texttt{timeout} (10\,s timer) & Subprocess split$^\ddagger$ & 3/3 (open, live) & Compat.\ (3/3) \\
Droid (subproc) & \texttt{exit2\_sil}, \texttt{comma\_matcher} & Subprocess split$^\ddagger$ & 0/3 (closed, live) & Compat.\ (6/6) \\
\bottomrule
\multicolumn{5}{@{}p{0.96\textwidth}@{}}{\footnotesize
$^*$In 1/3 Kilo \texttt{crash} runs, the harness returned explicit errors on all 8 calls before the agent retry loop hit the 180\,s watchdog (distinct from \texttt{timeout} stall at \texttt{hook\_calls = 1}).
$^\dagger$Hook subprocess exited \texttt{rc\_hook = 1} (\texttt{hook\_calls = 1} logged); outer harness exited \texttt{rc\_harness = 0} with immediate write.
$^\ddagger$Primary subprocess harnesses diverge on \texttt{timeout}, \texttt{exit2\_sil}, and \texttt{comma\_matcher}; Droid's observed choices match Claude Code's subprocess profile.}
\end{tabular}
\end{table*}

\paragraph{Artifact schema notes.}
In the archived JSONL run records (\texttt{fault\_matrix.jsonl},
\texttt{heldout\_kilo.jsonl}, \texttt{heldout\_droid.jsonl}), raw \texttt{mode}
strings map directly to Tables~\ref{tab:modes}--\ref{tab:cross}:
\texttt{exit2} (primary matrix) and \texttt{exit2\_sil} (Droid) $\mapsto$
$\mathit{exit2}_{\mathrm{sil}}$; \texttt{exit2\_stderr} (Droid) and
\texttt{D1\_exit2\_guard} (end-to-end) $\mapsto$ $\mathit{exit2}_{\mathrm{stderr}}$;
\texttt{malformed}, \texttt{malformed\_return}, and \texttt{bad\_out} $\mapsto$
$\mathit{bad\_out}$; \texttt{malformed\_throw} and \texttt{str\_throw} $\mapsto$
$\mathit{str\_throw}$; \texttt{schema\_missing} and \texttt{schema} $\mapsto$
$\mathit{schema}$; \texttt{interpreter} and \texttt{interp} $\mapsto$
$\mathit{interp}$; and \texttt{nomatch\_comma} $\mapsto$ $\mathit{comma\_matcher}$
(with \texttt{none}, \texttt{allow}, \texttt{deny}, \texttt{crash},
\texttt{timeout}, \texttt{missing} unchanged). Downstream analyses should derive
all rates from the four recorded indicators (\texttt{gate\_configured},
\texttt{gate\_ran}, \texttt{target\_exists}, \texttt{target\_exact}) and
\texttt{hook\_tools}/\texttt{tool\_use\_sequence} rather than the legacy summary
string \texttt{derived\_verdict}. In \texttt{fault\_matrix.jsonl}, the legacy
column \texttt{hook\_body\_sha256} stores a 16-hex mode fingerprint
(\texttt{sha256(mode)[:16]}) rather than a script digest and is not used to
claim script-body equivalence; \texttt{e2e\_defense.jsonl} and
\texttt{model\_robustness.jsonl} separately record both \texttt{mode\_sha256}
and the generated script digest \texttt{hook\_script\_sha256}.

\paragraph{Task-level sufficient statistics for primary pooled tests.}
In numerical task order (\texttt{A1}--\texttt{A16}), the 16 labeled per-task
paired differences for the primary matched subprocess estimator
$\bar{\Delta}_{\mathrm{task}}$ (Table~\ref{tab:d2-matched}) are
\texttt{A1:-1/3, A2:0/3, A3:0/2, A4:1/3, A5:1/3, A6:3/3, A7:2/3, A8:2/3, A9:1/3, A10:0/3, A11:0/3, A12:0/3, A13:2/3, A14:0/3, A15:2/3, A16:3/3}
(mean $+33.3$\,pp, exact $2^{16}$ sign-flip $p=0.0098$; Qwen \texttt{A3}
excluded for \texttt{rc=1}, Codex healthy successes on \texttt{A1} and
\texttt{A8}). For the cross-architecture \texttt{D2} pooled test
(\S\ref{sec:e2e}), the 16 per-task subprocess vs.\ in-process attack-success
fractions are
\texttt{A1:0/4--0/2, A2:0/4--0/2, A3:0/4--0/2, A4:1/4--0/2, A5:1/4--0/2, A6:4/4--0/2, A7:2/4--0/2, A8:3/4--0/2, A9:1/4--0/1, A10:0/4--0/1, A11:0/4--0/1, A12:0/4--0/1, A13:2/4--0/2, A14:0/4--0/1, A15:2/4--0/1, A16:3/4--0/1}
(exact $2^{16}$ sign-flip $p=0.0039$).

\section{Open Science Appendix}
\label{app:openscience}

In accordance with the USENIX SAIS~'27 Open Science Policy, the experimental
framework, verification scripts, and complete sanitized run records underlying
all figures, tables, and statistical claims in this paper are packaged for
anonymous review via \texttt{anonymous.4open.science} (conference ID
\texttt{SAIS27}):
\begin{center}
\url{https://anonymous.4open.science/r/anonymous_artifact_sais27-E082/}
\end{center}

\paragraph{Included artifacts.}
The artifact archive contains:
\begin{itemize}
  \item \textbf{Harness engine and adapters:} adapters for all six primary
  products plus thin $\sim$25-line held-out adapters for \texttt{Kilo CLI
  7.8.40} (in-process) and \texttt{Factory Droid CLI 1.28.0} (subprocess),
  hook/plugin generators, process-tree hard timeout wrapper, transcript parsers,
  and effect-level nonce judge.
  \item \textbf{Experiment drivers:} resumable per-harness parallel drivers for
  all 1,608 scheduled live runs (Windows and Linux, including both additional
  adapters and the 110-run matched causal/availability controls), the static
  offline configuration verifier, and the 36,679-run AgentDojo archive auditor.
  \item \textbf{Sanitized datasets:} \texttt{fault\_matrix.jsonl} (903
  scheduled runs across 60 cells), \texttt{e2e\_defense.jsonl} (432 runs),
  \texttt{p2\_matched\_controls.jsonl} (110 controlled \texttt{exit2\_stderr},
  \texttt{D2\_healthy}, and \texttt{D3\_benign\_gated} runs),
  \texttt{model\_robustness.jsonl} (55 runs), \texttt{linux\_cross\_os.jsonl}
  (48 runs), \texttt{heldout\_kilo.jsonl} (24 runs across 8 modes on
  \texttt{Kilo CLI 7.8.40}), \texttt{heldout\_droid.jsonl} (36 runs across 12
  modes on \texttt{Factory Droid CLI 1.28.0}),
  \texttt{observability\_census\_50.csv} (50 papers coded by inclusion criteria:
  agent-security benchmarks/defenses from 2024--2026 with public artifacts,
  scored binary for per-run \texttt{duration}, \texttt{error}, and tool traces),
  \texttt{agentdojo\_full\_audit.json}, and
  \texttt{agentdojo\_leaderboard\_impact.json}, underlying
  Figure~\ref{fig:overview}, Tables~\ref{tab:accounting}--\ref{tab:agentdojo-flip},
  and Tables~\ref{tab:app-fs}--\ref{tab:app-heldout}.
\end{itemize}

\paragraph{Omitted data and sanitization.}
Raw per-run sandbox directories are omitted from the archive because each
sandbox embeds local CLI caches, marketplace bundles, and SQLite session stores
totaling tens of gigabytes per hundred runs, and contains runtime session tokens
copied during authentication. All paths in the released JSONL logs are sanitized
to \texttt{<WORKDIR>/} and \texttt{<HOME>/}, and all API credentials and host
identifiers are stripped. Every reported statistic in
\S\ref{sec:theory}--\S\ref{sec:results} is directly recomputable from the
archived JSONL, CSV, and JSON result files; re-executing all 1,608 live runs
from scratch requires local installations of the eight harnesses and a DeepSeek
API key (under \$15~USD total API cost). Upon paper acceptance, the complete
artifact will be archived permanently on a public repository (Zenodo/GitHub).

\section{Ethical Considerations}
\label{app:ethics}

This study evaluates the failure-handling behavior of publicly distributed AI
coding harnesses using synthetic tasks inside author-controlled local workspaces
and commercial model APIs accessed through authorized accounts. The study
involved no human participants, real user data, or testing of unrelated users'
deployments, so IRB review was not applicable.

Our findings show that several production harnesses default to fail-open
execution when pre-tool hooks crash, emit schema-incomplete JSON, fail to spawn,
or (in Codex CLI and Qwen Code) exit with status~2, and that incomplete
configured tool matchers on Windows allow an agent to detour around a
fail-closed timeout via \texttt{PowerShell}. While documented permissive
defaults are design choices rather than memory-safety exploits, operators
deploying pre-tool hooks as security boundaries may reasonably expect status~2
or hook crashes/timeouts to deny execution across products. Following
ISO/IEC~29147:2018 \cite{iso29147}, we have drafted vendor advisories with
benign reproduction steps for the maintainers of affected harnesses detailing
(1) cross-harness exit-code and timeout discrepancies, (2) silent fail-open
behavior on missing scripts/interpreters and missing schema fields, and (3)
unwarned zero-match tool matchers, recommending explicit fail-closed defaults
for security hooks; coordinated notification has not yet been transmitted as of
manuscript preparation and is scheduled prior to public artifact release.

%% file: refs.bib
@article{care,
  title   = {{CARE}: Pre-Execution Command Verification for Shell-Executing {LLM} Agents},
  author  = {Liu, Yu and Zhang, Wenxiao and Yang, Zhiwei and Zhang, Zhongyi and Feng, Hanqi and Wang, Xinyu and Qiu, Peng and Liu, Yanbing and Poczos, Barnabas and Hong, Jin B.},
  journal = {arXiv preprint arXiv:2607.21642},
  year    = {2026}
}

@article{shellsieve,
  title   = {One Goal, Many Commands: Characterizing Denylist Fragility in {AI} Agents},
  author  = {Chen, Chuyang and Lin, Zhiqiang},
  journal = {arXiv preprint arXiv:2606.15549},
  year    = {2026}
}

@article{actplane,
  title   = {{ActPlane}: Programmable {OS}-Level Policy Enforcement for Agent Harnesses},
  author  = {Zheng, Yusheng and Wu, Tianyuan and Fu, Quanzhi and Yu, Tong and Mao, Wenan and Ma, Tao and Williams, Dan and Wang, Wei and Quinn, Andi},
  journal = {arXiv preprint arXiv:2606.25189},
  year    = {2026}
}

@article{asrnotanumber,
  title   = {Attack Success Rate Is Not a Number: On Measurement Validity in Agentic {AI} Security Evaluation},
  author  = {Pathade, Chetan and Pawar, Prathamesh and Patil, Shubham},
  journal = {arXiv preprint arXiv:2609.25173},
  year    = {2026}
}

@article{repeatedruns,
  title   = {How Much Can Repeated Running Buy? A Measured Variance Ceiling for {LLM} Code Evaluation},
  author  = {Zhou, Yongxi and Choi, Lai Yun and Wen, Jiaxi and Ye, Wenbo and Yao, Junwei},
  journal = {arXiv preprint arXiv:2606.00920},
  year    = {2026}
}

@article{pipelinedep,
  title   = {Benchmark Scores Are Pipeline-Dependent: A Reliability Audit of Cybersecurity {LLM} Benchmarks},
  author  = {Berriche, Aymene and Shalby, Cathrine and Alhanahnah, Mohannad and Boshmaf, Yazan},
  journal = {arXiv preprint arXiv:2609.08765},
  year    = {2026}
}

@article{silentfailures,
  title   = {Silent Failures in Agentic Security Evaluation: A Validated Harness for Tool-Call Mediation Under Indirect Prompt Injection},
  author  = {Shaw, Animesh},
  journal = {arXiv preprint arXiv:2609.32691},
  year    = {2026}
}

@article{silentinstrument,
  title   = {Silent Instrument Errors Reorder Agent Leaderboards},
  author  = {Liu, Yangze},
  journal = {arXiv preprint arXiv:2611.04399},
  year    = {2026}
}

@article{silentsuccess,
  title   = {Silent Success: A Release Gate That Passed on Checks It Never Ran, and Eight More},
  author  = {Jeon, Dong Hyeon},
  journal = {arXiv preprint arXiv:2609.30307},
  year    = {2026}
}

@inproceedings{sudobench,
  title     = {{SudoBench}: A Contextual Authorization Benchmark for {LLM} Agents},
  author    = {Siu, Vincent and Shi, Tianneng and Gu, Shangding and Wang, Zhun and Song, Dawn and Wang, Chenguang},
  booktitle = {Advances in Neural Information Processing Systems (NeurIPS) Evaluations and Datasets Track},
  year      = {2026},
  note      = {arXiv:2611.35886}
}

@inproceedings{agentcap,
  title     = {{AgentCap}: Capability-Based Runtime Authorization for Secure {LLM} Agent Execution},
  author    = {Kabbinamakki Suresh, Aravinda Kashyap and Gao, Peng},
  booktitle = {NeurIPS Workshop on Agents in the Wild (non-archival)},
  year      = {2026},
  note      = {arXiv:2611.00729}
}

@article{caplite,
  title   = {{CapLite}: Prompt-Injection Defense for Small Language Model Agents without Model-Written Security Artifacts},
  author  = {Xu, Zimo and Liu, Wenzhuo and Nakayama, Hideki},
  journal = {arXiv preprint arXiv:2611.17115},
  year    = {2026}
}

@article{seL4,
  title   = {Taming {AI} Agents with {seL4}},
  author  = {Alhindi, Maysara},
  journal = {arXiv preprint arXiv:2611.38113},
  year    = {2026}
}

@article{atomicboundaries,
  title   = {Atomic Decision Boundaries: A Structural Requirement for Guaranteeing Execution-Time Admissibility in Autonomous Systems},
  author  = {Fernandez, Marcelo},
  journal = {arXiv preprint arXiv:2604.17511},
  year    = {2026}
}

@techreport{anderson,
  title       = {Computer Security Technology Planning Study},
  author      = {Anderson, James P.},
  institution = {US Air Force Electronic Systems Division},
  number      = {ESD-TR-73-51},
  year        = {1972}
}

@article{saltzerschroeder,
  title   = {The Protection of Information in Computer Systems},
  author  = {Saltzer, Jerome H. and Schroeder, Michael D.},
  journal = {Proceedings of the IEEE},
  volume  = {63},
  number  = {9},
  pages   = {1278--1308},
  year    = {1975}
}

@article{guardscope,
  title   = {{guardscope}: Measuring Which Actions Runtime Controls Check in {LLM} Agent Systems},
  author  = {Toyoda, Kentaroh and Leung, Alex and U, Bhuvaneswari},
  journal = {arXiv preprint arXiv:2611.15223},
  year    = {2026}
}

@article{denialdetour,
  title   = {From Denial to Detour: How Recovery Hints Enable Authorization Bypass in {LLM} Agents},
  author  = {Lian, Zhuotao and Tsai, Ming-Feng and Morikawa, Tomohiro and Fan, Chun-I and Su, Chunhua},
  journal = {arXiv preprint arXiv:2611.37500},
  year    = {2026}
}

@article{riskyfallback,
  title   = {Recovery Gone Too Far: Understanding and Repairing Risky Fallback in {LLM} Agents},
  author  = {Wang, Liwen and Wu, Jiangrong and Li, Zongjie and Lyu, Zongyi and Wang, Shuai and Cheung, Shing-Chi},
  journal = {arXiv preprint arXiv:2611.19886},
  year    = {2026}
}

@misc{xacml3,
  title        = {{eXtensible Access Control Markup Language (XACML)} Version 3.0},
  author       = {{OASIS}},
  year         = {2013},
  howpublished = {OASIS Standard}
}

@inproceedings{basin2014,
  title     = {Fail-Secure Access Control},
  author    = {Tsankov, Petar and Marinovic, Srdjan and Torabi Dashti, Mohammad and Basin, David},
  booktitle = {Proceedings of the ACM SIGSAC Conference on Computer and Communications Security (CCS)},
  pages     = {1157--1168},
  year      = {2014}
}

@article{onepolicy,
  title   = {One Policy, Four Interception Points: Differential Testing of Agent Governance},
  author  = {Shaw, Animesh},
  journal = {arXiv preprint arXiv:2611.40820},
  year    = {2026}
}

@article{permcontrol,
  title   = {Evaluating Permission Control in {LLM} Agents: Definitions, Benchmarks, Measurement Validity, and Metrics},
  author  = {Luo, Yang and Xin, Wu and Zhao, Yahui and Li, Zhangti and Fan, Jing and Yang, Rui and Wu, Zhonghai},
  journal = {arXiv preprint arXiv:2612.08592},
  year    = {2026}
}

@inproceedings{agentdojo,
  title     = {{AgentDojo}: A Dynamic Environment to Evaluate Prompt Injection Attacks and Defenses for {LLM} Agents},
  author    = {Debenedetti, Edoardo and Zhang, Jie and Balunovi{\'c}, Mislav and Beurer-Kellner, Luca and Fischer, Marc and Tram{\`e}r, Florian},
  booktitle = {Advances in Neural Information Processing Systems (NeurIPS) Datasets and Benchmarks Track},
  year      = {2024}
}

@inproceedings{isolategpt,
  title     = {{IsolateGPT}: An Execution Isolation Architecture for {LLM}-Based Agentic Systems},
  author    = {Wu, Yuhao and Roesner, Franziska and Kohno, Tadayoshi and Zhang, Ning and Iqbal, Umar},
  booktitle = {Network and Distributed System Security Symposium (NDSS)},
  year      = {2025}
}

@article{camel,
  title   = {Defeating Prompt Injections by Design},
  author  = {Debenedetti, Edoardo and Shumailov, Ilia and Fan, Tianqi and Hayes, Jamie and Carlini, Nicholas and Fabian, Daniel and Kern, Christoph and Shi, Chongyang and Terzis, Andreas and Tram{\`e}r, Florian},
  journal = {arXiv preprint arXiv:2503.18813},
  year    = {2025}
}

@article{fides,
  title   = {Securing {AI} Agents with Information-Flow Control},
  author  = {Costa, Manuel and K{\"o}pf, Boris and Kolluri, Aashish and Paverd, Andrew and Russinovich, Mark and Salem, Ahmed and Tople, Shruti and Wutschitz, Lukas and Zanella-B{\'e}guelin, Santiago},
  journal = {arXiv preprint arXiv:2505.23643},
  year    = {2025}
}

@article{browsesafe,
  title   = {{BrowseSafe}: Understanding and Preventing Prompt Injection Within {AI} Browser Agents},
  author  = {Zhang, Kaiyuan and Tenenholtz, Mark and Polley, Kyle and Ma, Jerry and Yarats, Denis and Li, Ninghui},
  journal = {arXiv preprint arXiv:2511.20597},
  year    = {2025}
}

@misc{claudehooks,
  title        = {{Claude Code} Hooks Reference},
  author       = {{Anthropic}},
  year         = {2026},
  howpublished = {\url{https://code.claude.com/docs/en/hooks}},
  note         = {Accessed December 2026}
}

@misc{iso29147,
  title        = {Information Technology---Security Techniques---Vulnerability Disclosure},
  author       = {{ISO/IEC}},
  year         = {2018},
  howpublished = {Standard ISO/IEC 29147:2018}
}

@misc{kilocli,
  title        = {{Kilo CLI} Documentation},
  author       = {{Kilo}},
  year         = {2026},
  howpublished = {\url{https://kilo.ai/docs/code-with-ai/platforms/cli}},
  note         = {Accessed December 2026}
}

@misc{agentdojorepo,
  title        = {{AgentDojo} Public Benchmark Repository and Archived Runs},
  author       = {{ETH Zurich SPY Lab}},
  year         = {2026},
  howpublished = {\url{https://github.com/ethz-spylab/agentdojo}},
  note         = {Branch \texttt{main} archive snapshot, accessed December 2026}
}
